\documentclass[preprint,12pt,authoryear]{elsarticle}

\usepackage{graphicx}
\usepackage{amssymb}

\usepackage{subcaption}

\usepackage{xcolor}
\usepackage{soul}

\usepackage{multirow}
\usepackage{amsmath}
\usepackage{setspace}

\usepackage{booktabs}
\usepackage{siunitx}

\usepackage{natbib}

\usepackage{hyperref}

\usepackage{makecell}

\journal{Journal of Hydrology}

\begin{document}

\begin{frontmatter}


\title{An Agentic Framework with Band-Targeted Conditional Diffusion Augmentation for Predicting Episodic Peak Aquifer Recharge Events Critical for Groundwater Sustainability }


\author[1]{Pramod Lekhak}\corref{cor1}
\author[1]{Debaditya Chakraborty}
\author[2]{Hakan Ba\c sa\u gao\u glu}
\author[2]{F. Paul Bertetti}

\address[1]{School of Civil and Environmental Engineering, and Construction Management, University of Texas San Antonio, One UTSA Circle, San Antonio, TX, 78249, USA }
\address[2]{Edwards Aquifer Authority, San Antonio, TX 78215, USA}
\cortext[cor1]{corresponding author: pramod.lekhak@my.utsa.edu}

\begin{abstract}

Episodic high-recharge events are critical for replenishing karst aquifers in semi-arid regions, but data-driven models often perform poorly for these events because they are rare and underrepresented in training data. We present the first application of conditional Denoising Diffusion Probabilistic Models (DDPM) for tabular hydrologic data augmentation, generating synthetic recharge samples within upper-tail quantile bands (70--100th percentile). The DDPM framework couples an artificial intelligence (AI) predictor, Extremely Randomized Trees, with physically constrained post-generation filtering. An agentic optimization protocol automates 50 hyperparameter experiments, 15-seed reproducibility tests, and five denoiser-architecture comparisons. We applied the framework to identify high-recharge subbasins across seven basins in the Edwards Aquifer Region of south-central Texas, USA, including basins with frequent zero-recharge conditions and one basin where default augmentation initially failed. Default DDPM augmentation improved the 95th-percentile tail prediction skill ($R^2$) by 0.02--0.59 in five basins, with mixed results in the other two. Agentic optimization resolved augmentation failures and improved tail $R^2$ by 0.02--0.57 across all basins, with 15-seed testing confirming stable mean improvements over baseline models. SHAP analysis identified precipitation as the most influential predictor of episodic recharge in five basins. In the other two, where zero-recharge conditions occurred more than 10\% of the time, a drought index was the dominant predictor, likely reflecting frequent disruption of focused recharge along ephemeral streams or the importance of antecedent moisture. The resulting subbasin rankings may help prioritize conservation easements and monitoring. By integrating DDPM with agentic optimization, the framework advances AI-based prediction of sporadic hydrologic extremes. 
\end{abstract}


\end{frontmatter}

\section{Introduction}
\label{Intro}

A recent global analysis revealed widespread groundwater-level declines during the twenty-first century, particularly in arid and semi-arid regions with extensive agricultural land use, with nearly 30\% of regional aquifers exhibiting accelerating declines over the past four decades \citep{Jasechko2024}. Increasing domestic, irrigation, and industrial water demands, driven by population growth, technological advancements (e.g., data centers and digital infrastructures), and global climate change, have further intensified pressure on groundwater resources. 

Precipitation and temperature are the principal climatic drivers of aquifer recharge, which plays a critical role in aquifer sustainability and climate resilience \citep{SHARMA2026102336, MOECK2020137042}. When recharge rates consistently fall below groundwater withdrawals, aquifer storage and productivity decline, potentially threatening long-term water security \citep{Jasechko2024,UNESCO2022}. Despite its pivotal role for sustainable aquifer management, accurately estimating aquifer recharge remains challenging, particularly in karst aquifers in semi-arid regions, where recharge is spatially variable and sporadic \citep{Mekonen2023, SanzPerez2025,SHARMA2026102336}. 

Several factors contribute to this challenge. First, basin-scale aquifer recharge cannot be measured directly and is instead inferred from numerical simulations, groundwater-level observations, tracer analyses, or other indirect methods \citep{BEYENE202451}. Second, although high-magnitude recharge events contribute disproportionately to total aquifer recharge in semi-arid regions, they occur sporadically, resulting in limited observations and making it difficult to establish robust statistical relationships for predictive modeling. Third, while basin-average recharge estimates are commonly used to support groundwater management decisions, individual recharge basins may contain preferential recharge-enhancing corridors or hot spots that dominate spatial distribution of recharge. Moreover, the location and contribution of these recharge-enhancing corridors may shift under changing climate and land-use conditions, introducing additional uncertainty into recharge predictions. Addressing these challenges is important because karst aquifers, characterized by dissolution features and conduit-flow systems, underlie approximately 14\% of the Earth’s ice-free land \citep{Stevanovic2019}.

Artificial intelligence (AI) has been increasingly applied to modeling and predicting extreme climate events \citep{CampsValls2025,Materia_et_al_2024}, and more recently, to aquifer recharge prediction \citep{Elmotawakkil_et_al_2025,Jung_et_al_WRR2024,SHARMA2026102336}. Convolutional neural networks, recurrent neural networks, and hybrid deep-learning architectures have been applied to groundwater systems, with varying degrees of success \citep{w15173118}. At the global scale, \citet{Jung_et_al_WRR2024} applied ensemble neural networks with SHapley Additive Explanation (SHAP) to estimate aquifer recharge, achieving reliable predictive accuracy while identifying precipitation and vegetation cover as the primary drivers. More recently, \citet{Elmotawakkil_et_al_2025} demonstrated that deep-learning models specifically designed for tabular hydrologic data can improve recharge prediction in data-scarce arid basins.

Alternatively, tree-based ensemble AI models have been applied to predict aquifer recharge using tabular hydroclimatic data. \citet{Banerjee2024} evaluated several deep-learning and ensemble-learning models for estimating aquifer recharge from groundwater-level data and found that Extreme Gradient Boosting (XGBoost) achieved the highest predictive accuracy. They subsequently used XGBoost to project aquifer recharge 15 years into the future using climate projections from global climate models. \citet{SHARMA2026102336} developed a serial hybrid explainable AI (XAI) and numerical modeling framework to reconstruct aquifer recharge from historical tabular hydroclimatic data and project future recharge through the end of century using statistically downscaled climate data from global climate models under different CO\textsubscript{2} emission scenarios. Among the AI models evaluated, Extremely Randomized Trees (ERT) achieved the best performance, effectively capturing sporadic recharge events in a semi-arid region. The XAI framework demonstrated strong learning ability and generalizability while quantifying the relative contributions of each predictor to recharge estimates. Moreover, it enabled the probabilistic identification of hydroclimatic conditions favorable for enhanced recharge in targeted basins. Although these studies identified region-specific drivers of aquifer recharge, they were not designed to investigate the presence and spatial distribution of preferential recharge at the subbasin-scale.

A common limitation of AI-based modeling approaches, including deep learning, ensemble methods, and hybrid architectures, is their limited ability to accurately represent the upper tail of recharge distributions, because extreme events are underrepresented in the training data \citep{SHARMA2026102336}. Although extreme recharge events can disproportionately influence aquifer storage and productivity, they occur infrequently. Consequently, AI models often have insufficient upper-tail events in training datasets, resulting in reduced predictive accuracy for extreme recharge conditions.

To address challenges associated with limited data in the upper tails of recharge distributions and the representation of the extreme events, \citet{Gu2025} reviewed recent advances in synthetic data generation and highlighted the continuing difficulty of producing physically plausible samples of extreme events. Synthetic data generation methods, including Generative Adversarial Networks (GANs), Variational Autoencoders (VAEs), and diffusion models, have been widely applied across various domains \citep{Lu2025}. Among conventional oversampling approaches, the Synthetic Minority Over-sampling Technique (SMOTE) \citep{Chawla2002} remains one of the most widely used oversampling methods. It generates synthetic samples by interpolating between nearest neighbor observations in feature space. However, because SMOTE does not preserve conditional feature-target relationships, its applicability to environmental and hydroclimatic datasets is limited because physically consistent dependencies between predictors and target variables must be maintained. In hydrological applications, \citet{w16070949} generated synthetic groundwater-level time series using the Synthetic Data Vault (SDV), achieving moderate data-quality scores but without targeting extreme or specific quantile ranges. \citet{w18020214} evaluated Conditional Tabular GANs (CTGAN) for environmental applications, including river water-quality modeling, and reported difficulties in reproducing ecological dependencies and seasonal covariation.

Among synthetic data generation approaches, Denoising Diffusion Probabilistic Models (DDPM) \citep{Ho2020} have emerged as a powerful framework by learning to reverse a gradual noise-perturbation process. Building on this concept, \citet{Kotelnikov2023} introduced Tabular Diffusion Denoising Probabilistic Model (TabDDPM), one of the first diffusion model specifically designed for tabular data, which accommodates mixed continuous and categorical features through separate Gaussian and multinomial diffusion processes. Their results showed that TabDDPM outperformed GAN- and VAE-based approaches when tested on machine learning utility benchmarks. Subsequent studies have similarly shown that diffusion models generally outperform GANs and VAEs for tabular data synthesis in terms of statistical fidelity and downstream utility \citep{VillaizanVallelado2025}. More recently, Wasserstein autoencoders have also emerged as a promising alternative for tabular data generation \citep{WANG2025107208}. For environmental time series, \citet{Tashiro2021} extended diffusion models to Conditional Score-based Diffusion for imputation (CSDI), reporting 40–65\% improvement over existing probabilistic imputation methods. However, their work focuses on missing data imputation rather than synthetic augmentation of extreme events, which remains a key challenge in hydrological applications.

To our knowledge, conditional diffusion models have not been applied to generate synthetic tabular hydroclimatic data for groundwater recharge prediction. Existing applications of generative models in hydrology have primarily focused on missing data imputation \citep{w15173118,Tashiro2021} or full-distribution synthesis \citep{w16070949}, rather than targeted augmentation of rare extreme events. Although TabDDPM \citep{Kotelnikov2023} represents a closely related approach, it is designed to generate synthetic samples across the entire data distribution rather than selectively augment observations within specific quantile bands where data scarcity is most pronounced.  

\citet{Adombi2025} emphasized the need for hydrologic modeling frameworks that integrate domain knowledge with data-driven approaches. In parallel, agentic AI, in which large language model (LLM)-based agents autonomously plan, execute, and evaluate modeling tasks, has recently begun to emerge in hydrology. \citet{Yan2026} defined a six-level framework of AI-agent autonomy in hydrologic modeling and developed a Level-4 LLM-powered agent that translates natural-language requests into data retrieval, model execution, diagnostics, and reporting, demonstrating its feasibility for the July 2025 Texas flash flood. \citet{Tudaji2026} developed HydroCraft, a web-based hydrological modeling platform integrated with an LLM agent that provides user guidance and automates tasks such as watershed delineation, data preparation, and parameter calibration. \citet{Li2026} showed that general-purpose LLMs often fail to represent complex hydrological processes appropriately and developed HydroAIM, an agentic LLM-based framework that autonomously built hydrologic forecasting models, achieving a 92.8\% success rate across 125 modeling tasks. However, these applications use agents to automate the construction and execution of hydrologic models, including simulations of individual extreme events. Agentic AI has not yet been used to address the underrepresentation of extreme events in the training data of AI models, for example by optimizing generative data augmentation to improve the prediction of episodic aquifer recharge.

Motivated by this gap, the primary objective of this study is to develop a novel agentic AI modeling framework that generates targeted extreme recharge samples to augment the historical recharge data in the training dataset, thereby reducing bias toward non-extreme recharge events and improving the prediction of upper-tail (sporadic, high-magnitude) aquifer recharge events within the 70\textsuperscript{th}--100\textsuperscript{th} percentiles (P70--P100). To achieve this objective, we developed an agentic AI–ERT framework built on a conditional DDPM pipeline. This study makes three major contributions: First, we formulate conditional DDPM to generate targeted synthetic recharge samples within upper-tail quantile bands. The generated samples are subsequently used to augment the training data of a tree-based ensemble model. To the best of our knowledge, this is the first application of diffusion-based generative modeling to improve aquifer recharge prediction. Second, we evaluate the accuracy and effectiveness of the proposed framework using upper tail-specific metrics that directly assess predictive skill for infrequent, extreme recharge events. Third, we implement a multi-stage automated experimentation protocol using an agentic AI framework \citep{karpathy2026autoresearch}, in which an autonomous agent iteratively designs, executes, and evaluates numerical experiments with minimal human intervention. Unlike recent agentic applications that automate hydrologic model construction and execution \citep{Yan2026,Tudaji2026,Li2026}, our agent optimizes the generative augmentation and evaluates its robustness across random seeds and denoiser architectures.

To demonstrate the validity and practical use of this agentic AI framework, we apply it to seven basins within the Edwards Aquifer system, one of the world’s most productive aquifer systems, located in south-central Texas, USA. Episodic, high-recharge events are associated with focused recharge along streambeds. These events are supplied in part by surface runoff from the Contributing Zone that drains into streams, which then lose water to the aquifer as they cross the Recharge Zone. This focused recharge accounts for 70--80\% of total aquifer recharge in the karst region \citep{Sun2020}. This contrasts with \citet{REN2025133742}, who reported that extreme precipitation events reduced recharge efficiency in a shallow karst aquifer because of enhanced surface runoff. The basins across the EAR encompass both conventional and zero-inflated recharge regimes, with the latter characterized by frequent periods of no recharge. The framework is designed to support the identification and prioritization of conservation easement sites, which are critical for enhancing aquifer sustainability, strengthening climate-resilience, and protecting groundwater-dependent ecosystems within the broader water-food-energy-environment nexus.

\section{Materials and Methods}
\label{Sec:Methods}
\noindent \subsection{Study Area}

\begin{figure}[h!]
\centering
\includegraphics[width=1.0\textwidth]{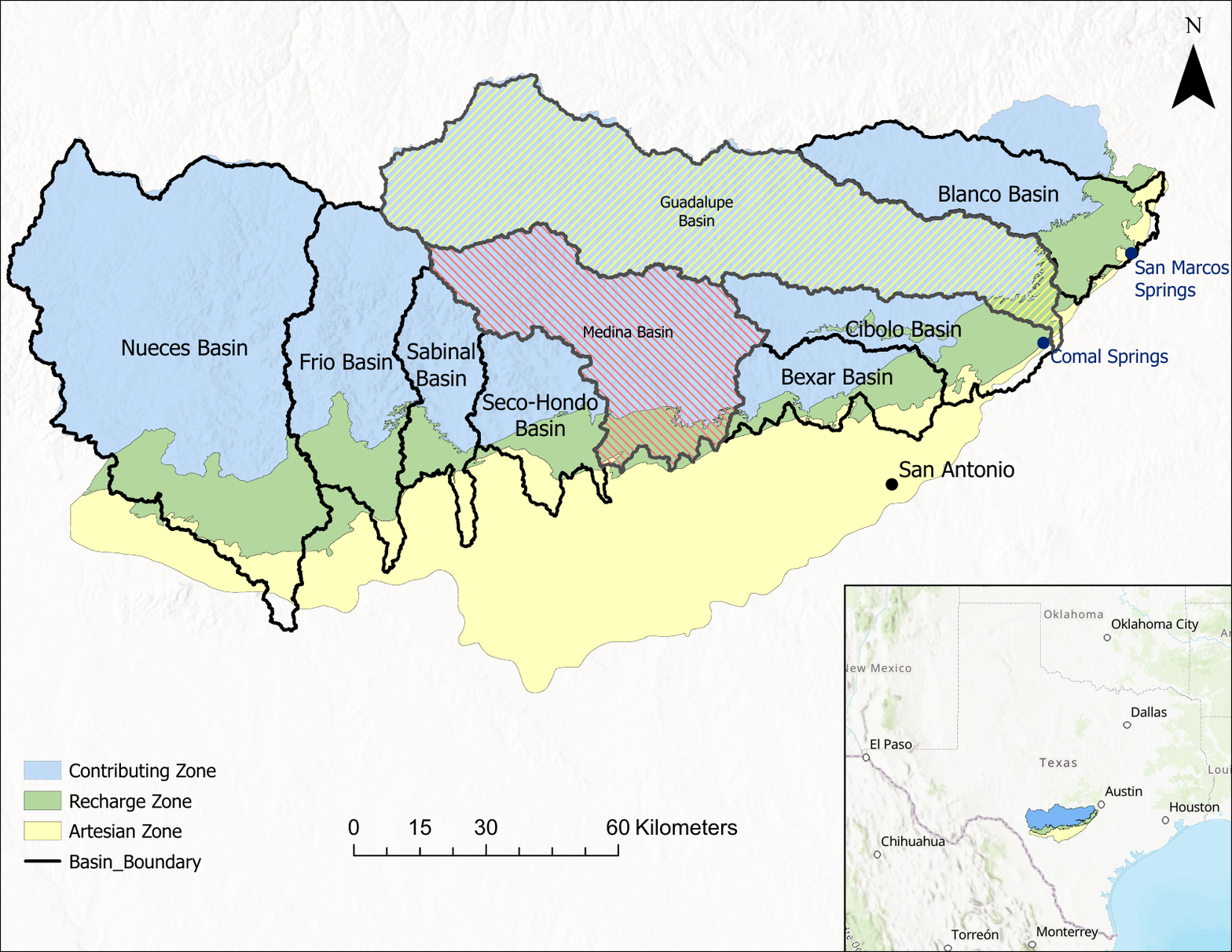}
\caption{Map of the Edwards Aquifer Region in south-central Texas, USA, showing its three major zones: The Contributing Zone, the Recharge Zone and the Artesian Zone, from north to south. Ecologically important Comal and San Marcos springs serve as the primary natural outlets of the aquifer. Cross-hatched basins were excluded from the analysis, for the reasons explained in the text. }
\label{fig:location_map}
\end{figure}

The Edwards Aquifer(Figure~\ref{fig:location_map}), located in south-central Texas, USA, is a highly productive karst aquifer that supplies drinking water to more than two million people while sustaining ecologically important flows at Comal and San Marcos springs. The aquifer system comprises three zones: the Contributing Zone, which generates precipitation-driven surface runoff that drains into streams flowing into the Recharge Zone; the Recharge Zone, where surface runoff and streamflow infiltrate through outcropping Edwards limestones; and the Artesian Zone, where groundwater is stored under confined and pressurized conditions and most groundwater wells are located (\citeauthor{Lindgren2004}~\citeyear{Lindgren2004}).

Aquifer recharge occurs primarily through direct infiltration from precipitation across interstream areas (diffuse recharge) and along stream channels (focused recharge) within the Recharge Zone. Recharge rates are controlled by precipitation amount, temperature, evapotranspiration, antecedent soil moisture conditions, and the spatial distribution of karst features. Consequently, recharge exhibits spatiotemporal variability, with relatively sporadic extreme precipitation events contributing disproportionately to annual recharge volumes \citep{SHARMA2026102336}.
The region has experienced several severe hydrological droughts since the 1930s. In response, drought mitigation strategies, including mandated groundwater pumping restrictions and monetarily incentivized, water leasing, and pumping forbearance agreements, have been developed since the early 2000s and implemented to maintain aquifer sustainability and protect its associated spring ecosystems \citep{NASEM2018}. Recent AI-based counterfactual analysis using statistically downscaled climate data projections from global climate models (GCM) demonstrated that these mitigation strategies could effectively enhance the aquifer’s long-term sustainability under projected future climate scenarios  \citep{SHARMA2026102336}.

Aquifer recharge for each basin across the Edwards Aquifer Region (EAR) is estimated by the U.S. Geological Survey (USGS) using streamflow measurements and precipitation data.  Recharge is calculated from the difference in streamflow between upstream and downstream streamflow-gaging stations within the Recharge Zone, combined with estimated runoff generated between the gaging stations \citep{Puente1978}. Monthly basin-average recharge estimates across the EAR are available dating back to the 1930s. Summary statistics for historical recharge for all basins are presented in Table \ref{tab:recharge_stats}.  

\begin{table}[h!]
\centering
\small
\caption{Summary statistics of monthly aquifer recharge across basins in the Edwards Aquifer Region through December 2023.}
\label{tab:recharge_stats}
\begin{tabular}{l c
                S[table-format=1.2e1]
                S[table-format=1.2e1]
                S[table-format=1.2e1]
                S[table-format=2.1]}
\toprule
Basin & {Min (m$^3$)} & {Max (m$^3$)} & {$\mu^{*}$ (m$^3$)} & {$\sigma^{\dagger}$ (m$^3$)} & {\% zero recharge} \\
\midrule
Blanco      & 0 & 1.15e8 & 4.77e6 & 7.64e6 & 3.7  \\
Cibolo      & 0 & 2.70e8 & 1.08e7 & 1.88e7 & 1.6  \\
Bexar       & 0 & 1.47e8 & 6.82e6 & 1.38e7 & 13.3 \\
Seco-Hondo & 0 & 3.33e8 & 1.08e7 & 2.34e7 & 1.9  \\
Sabinal     & 0 & 8.08e7 & 4.01e6 & 6.81e6 & 11.6 \\
Frio        & 0 & 2.64e8 & 1.37e7 & 2.26e7 & 0.6  \\
Nueces      & 0 & 3.28e8 & 1.31e7 & 2.77e7 & 2.6  \\
\bottomrule
\end{tabular}

\begin{minipage}{\linewidth}
\footnotesize $^{*}$Mean value; $^{\dagger}$standard deviation.
\end{minipage}
\end{table}

The Seco-Hondo, Nueces, and Cibolo-Dry Comal (Cibolo) basins have experienced the largest individual recharge events, whereas Nueces, Frio-Dry Frio (Frio), and Seco-Hondo exhibit the highest historical-average recharge.  These statistics indicate that the westernmost recharge basins are particularly important for the sustainability and overall productivity of the Edwards Aquifer. Among these basins, the Nueces basin contributes substantially to aquifer recharge because of its size and large perennial stream. Although the Guadalupe basin also has a large Contributing Zone, seepage studies indicated that it contributes negligibly to recharge within EAR; therefore, it was excluded from this analysis. Moreover, recharge in the Medina basin is likely strongly influenced by interformational flow and/or seepage from Medina Lake. A substantial fraction of present-day recharge reflects cumulative past contributions stored and routed through the adjacent aquifer systems or the lake rather than direct streamflow or precipitation-driven infiltration. Because these reservoir-regulated recharge processes fall outside the recharge processes investigated in this study, the Medina basin was also excluded from the analysis. 

USGS recharge estimates are widely regarded as the most reliable recharge dataset for the EAR and have been extensively used to support water management and planning. These estimates are reported as basin-average monthly totals within the Recharge Zone, with the hydrologic influence of the Contributing Zone represented indirectly through its contribution to streamflow entering the Recharge Zone. Consequently, this approach does not resolve the relative contributions of individual subbasins within the Contributing Zone or the spatial variability of effective recharge within the Recharge Zone of each basin. Identifying subbasin-scale recharge zonation within the Contributing and Recharge Zones could be critical for identifying and prioritizing conservation easements and supporting the long-term sustainability of the aquifer.  In this study, we develop an agentic AI-based framework to identify subzones within the Contributing and Recharge Zones that contribute most effectively to basin-scale aquifer recharge.  Because the Artesian Zone does not contribute to aquifer recharge, it was excluded from the analysis.


\noindent \subsection{Datasets}
Gridded climate data were obtained from the PRISM dataset, from which SPEI drought indices were calculated, while basin-average aquifer recharge estimates were provided by the USGS. Because the recharge estimates are available only at monthly resolution, all datasets were prepared as monthly time series to ensure temporal consistency.

\noindent \textbf{Climate Data.} Monthly precipitation ($P$), maximum temperature ($T_{\max}$), and minimum temperature ($T_{\min}$) were obtained from the Parameter-elevation Regressions on Independent Slopes Model (PRISM) gridded climate dataset at $\sim$4~km resolution \citep{PRISM2026}. Although PRISM provides continuous monthly records from 1895 onward, the analysis period was limited to January 1934 through December 2023 to match the availability of USGS recharge estimates at the time of this study. For each subbasin, monthly PRISM values were averaged over all grid cells within the subbasin boundary in ArcGIS Pro to produce subbasin-average monthly time series.

\noindent \textbf{SPEI Drought Indices.} The Standardized Precipitation--Evapotranspiration Index (SPEI) \citep{VicenteSerrano2010} was calculated for each subbasin at six accumulation windows (3, 6, 9, 12, 18, and 24 months). Short-term windows (3 months) generally characterize agricultural drought; medium-term windows (6--12 months) capture seasonal to annual drought affecting streamflow, reservoir storage, and groundwater recharge; and long-term windows (18--24 months) represent prolonged drought affecting groundwater storage, aquifer recharge, and ecosystem resilience. Potential evapotranspiration (PET) was estimated using the temperature-based Hargreaves--Samani method \citep{Hargreaves1985}, with extraterrestrial radiation derived from each subbasin's centroid latitude following the FAO-56 formulation \citep{allanCropEvapotranspirationGuidelinesComputing1998}. The monthly climatic water balance ($D = P - \mathrm{PET}$) was accumulated over each window, and SPEI values were calculated by fitting a log-logistic (Fisk) distribution to the training period (1934--1999). The fitted distribution parameters were then applied unchanged to the full 1934--2023 record, ensuring that no information from the test period leaked into the AI modeling.

\noindent \subsection{Agentic AI-based framework }

The original feature set comprised gridded monthly climate variables ($P$, $T_{\max}$, and $T_{\min}$) and SPEI drought indices at multiple accumulation windows, while the target variable consisted of basin-average monthly USGS recharge estimates. The EAR was selected to validate and demonstrate the practical application of the agentic AI-based framework for enhanced prediction of upper-tail recharge events, which are critical for replenishing the regional aquifer and sustaining its water supply.

\begin{figure}[h!]
\centering
\includegraphics[width=1.0\textwidth]{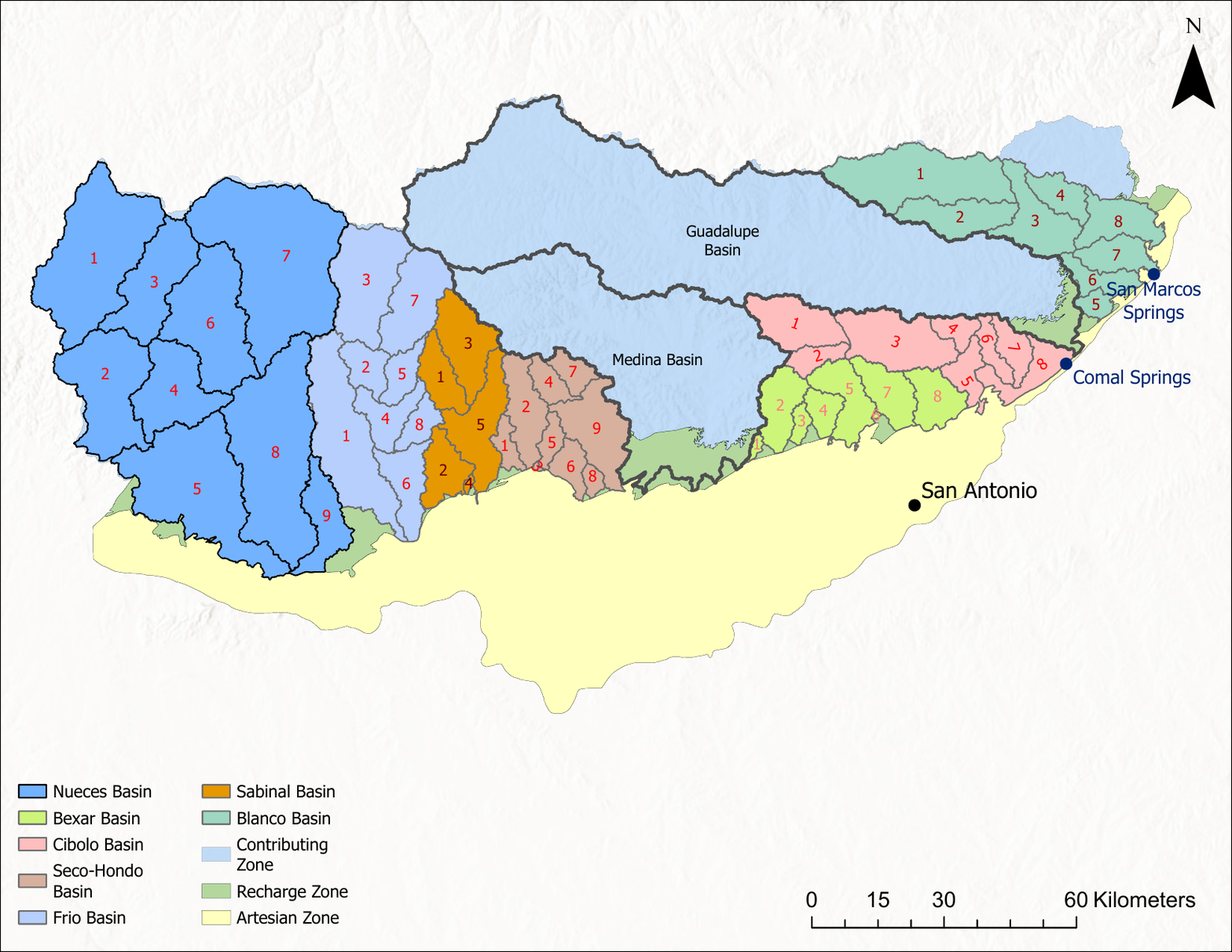}
\caption{Map showing the delineation and spatial extent of the subbasins within each study basin. }
\label{fig:subbasins}
\end{figure}

Figure~\ref{fig:subbasins} illustrates the delineation of subbasins within each basin selected for this study. Each basin was divided into subbasins to achieve a target of approximately 10 data points per predictor. Most basins met this threshold. Subbasins were delineated from a Digital Elevation Model (DEM) in ArcGIS Pro using the Spatial Analyst Hydrology tools, with the stream definition-threshold calibrated for each basin and the output clipped to the recharge and contributing zones.  For each subbasin, the gridded hydroclimatic variables were spatially averaged over the corresponding polygon to generate areal mean values. Consequently, the feature set for each basin consisted of subbasin-averaged monthly time series of $P$, $T_{\max}$, $T_{\min}$, and SPEI at multiple accumulation windows for all subbasins, paired with the corresponding basin-averaged monthly recharge time series as the target variable.

The Extremely Randomized Trees (ERT) model \citep{Geurts2006}] was selected as the predictive AI model for the ERT-Diffusion pipeline because it achieved the highest accuracy in recharge predictions for the EAR among the AI models evaluated by \citep{SHARMA2026102336}. To account for spatial heterogeneity in hydrogeological characteristics across the EAR, an independent ERT model was formulated and trained for each basin.  
The ERT-Diffusion pipeline comprises an initial feature-engineering stage (Step 0) followed by five sequential modeling steps (Steps 1–5), organized into two phases. Phase 1 establishes the core modeling workflow, including ERT baseline development and target variable transformation, conditional diffusion model training, band-targeted synthetic data generation, evaluation of ERT models trained on the augmented dataset combining original recharge data and synthetic upper-tail recharge samples, and SHAP-based explainability. Building on the final ERT model, engineered features, and augmented datasets generated in Phase 1, Phase 2 implements a multistage agentic AI protocol designed to autonomously optimize, validate, and stabilize the modeling pipeline. In Phase 2, feature engineering was re-performed only for the Sabinal basin, where a limited subset of SPEI accumulation windows, lag times, and rolling-window configurations was evaluated to further improve model performance. Figures~\ref{fig:3A} and~\ref{fig:3B} provides an overview of the complete ERT-Diffusion framework.

\begingroup
\renewcommand{\thefigure}{3A}
\renewcommand{\theHfigure}{3A}
\begin{figure}[p]
    \centering
    \includegraphics[width=\linewidth,height=1.0\textheight,keepaspectratio]{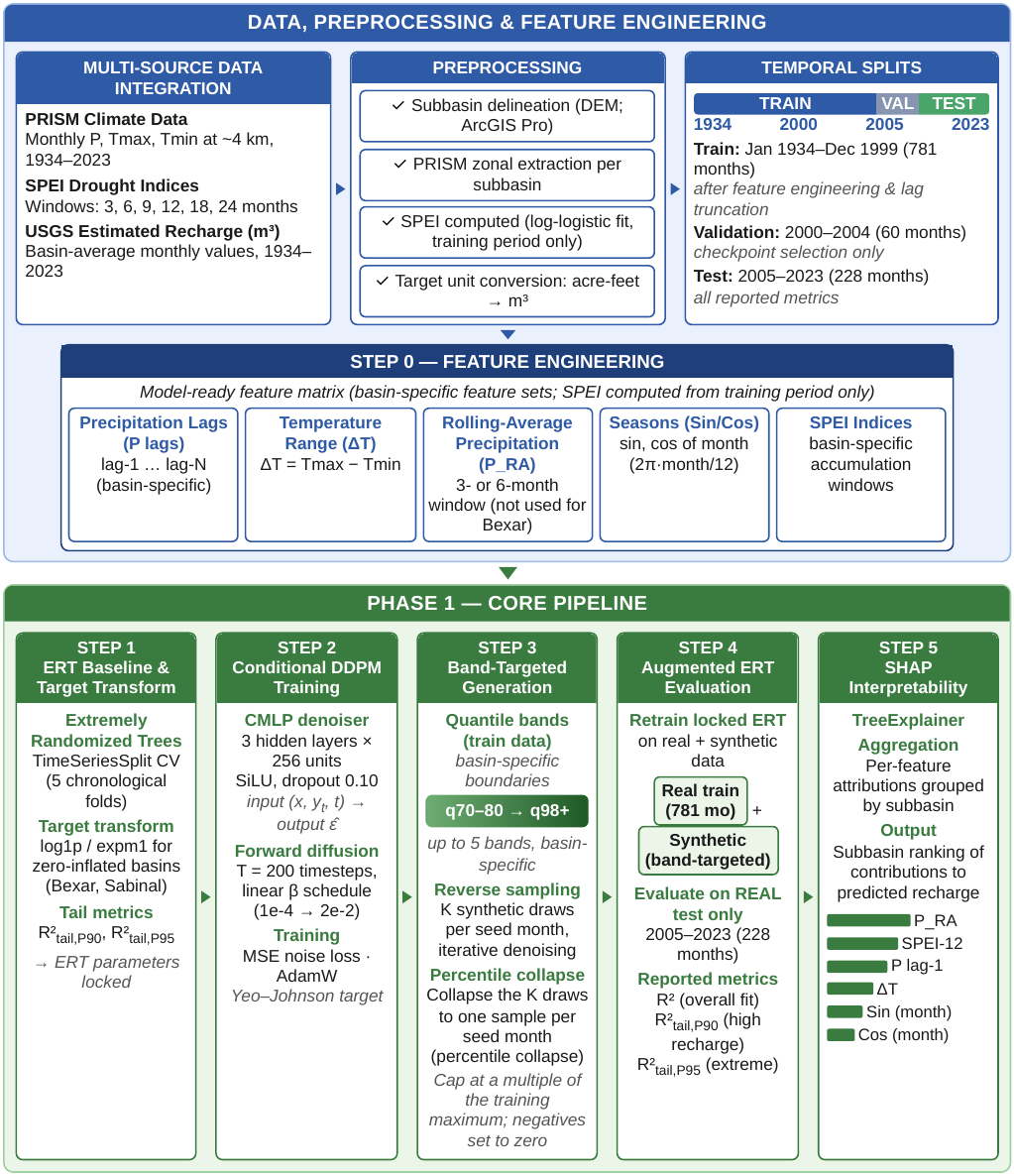}
    \caption{ERT--Diffusion pipeline for generative AI-based augmentation of groundwater
    recharge data. (1) Data preparation: PRISM climate data, SPEI indices, and USGS
    recharge estimates (Section 2.3) are preprocessed by basin (Section 2.2), split into
    training, validation, and test sets (Section 2.4), and used for feature engineering
    (Step 0). (2) Phase 1 core pipeline: ERT baseline and target transformation (Step 1),
    conditional DDPM training with a CMLP denoiser (Step 2), band-targeted synthetic
    generation with quantile collapse (Step 3), augmented ERT evaluation using $R^2$,
    $R^2_{\mathrm{tail,P90}}$, and $R^2_{\mathrm{tail,P95}}$ (Step 4), and SHAP
    interpretability (Step 5).}
    \label{fig:3A}
\end{figure}
\endgroup

\begingroup
\renewcommand{\thefigure}{3B}
\renewcommand{\theHfigure}{3B}
\begin{figure}[!t]
    \centering
    \includegraphics[width=\linewidth]{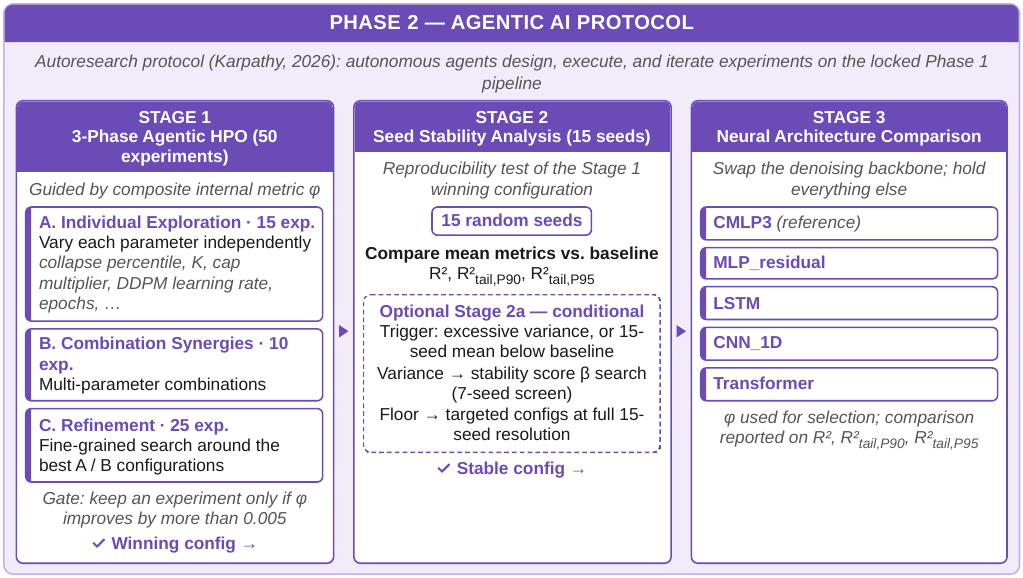}
    \caption{Phase~2 agentic AI protocol: hyperparameter optimization over 50 experiments (Stage~1), 15-seed reproducibility analysis of the Stage~1 winning configuration, with an optional conditional re-optimization (Stage~2a) when variance is high or the mean falls below the baseline (Stage~2), and comparison of five denoising architectures (Stage~3).}
    \label{fig:3B}
\end{figure}
\endgroup
\addtocounter{figure}{-1}

    \label{fig:Flowchart_Pipeline}
\setcounter{secnumdepth}{4}
\renewcommand{\theparagraph}{\thesubsubsection.\arabic{paragraph}}

\noindent \subsubsection{Phase 1: Baseline Modeling Framework} 

Phase 1 establishes a functional ERT–diffusion pipeline for each basin using a consistent modeling framework. Specifically, an augmented data set is generated by combining the observed recharge data, including episodic high-recharge events, and synthetic samples for upper-tail recharge events, generated using an AI-based diffusion and denoising framework, to balance low- and high-recharge events in the training dataset. The ERT baseline model, with a fixed set of hyperparameters, a single random seed, and a single denoising architecture, is applied to the augmented data. 

\paragraph{Feature Engineering (Phase 1 -- Step 0)}
\label{sec:feature_eng}
\mbox{}

Subbasin-averaged precipitation ($P$), its lags, rolling-mean $P$ ($P_{\mathrm{RA}}$), and SPEI at multiple accumulation windows were included as AI model features. Additional engineered features included the monthly temperature range ($\Delta T = T_{\max} - T_{\min}$) calculated at subbasin scale and two basin-wide circular seasonal encodings, $[\sin(2\pi m/12),\ \cos(2\pi m/12)]$, where $m$ is the calendar month ($m = 1, \ldots, 12$), calculated at the basin scale. Lagged $P$ variables ($P_{t-1}$ through $P_{t-N}$) were generated to capture the delayed hydrologic response to precipitation, while $P_{\mathrm{RA}}$ was used to smooth short-term variability. The circular seasonal features were introduced to capture the cyclical nature of annual seasonality. Monthly $\Delta T$ was included as a proxy for atmospheric evaporative demand, cloud cover, and continentality. Although $T_{\max}$ and $T_{\min}$ were used to estimate potential evapotranspiration (PET) with the Hargreaves--Samani method for the SPEI calculation, they were not retained as predictors to avoid redundancy.

These features from all subbasins contained within a particular basin were collectively used to predict basin-average USGS recharge estimates, which served as the target variable. The ERT model was used to support feature engineering through the iterative identification of the most influential predictors to improve overall predictive performance. A consistent temporal split was applied across all subbasins to ensure strict separation among the training, validation, and test periods. The training period spanned January 1934 through December 1999 (781 months, after feature engineering, and lag and window truncation). The validation period covered January 2000 through December 2004 (60 months) and was used mainly for diffusion model checkpoint evaluation. The test period extended from January 2005 through December 2023 (228 months), from which all reported performance metrics were computed. To prevent data leakage, all preprocessing steps, including feature scaling, SPEI distribution fitting, feature selection, and hyperparameter optimization were performed exclusively on the training dataset. The resulting parameters were then applied unchanged to the validation and test datasets. 

Based on the Phase~1 feature engineering analysis, the number of $P$ lags was set to 2 for the Bexar, Cibolo, Frio, Nueces, and Seco--Hondo basins and to 4 for the Blanco and Sabinal basins. A 3-month rolling-average $P$ ($P_{\mathrm{RA3}}$) yielded the highest prediction accuracy for the Cibolo, Frio, Nueces, Seco--Hondo, and Sabinal basins, whereas a 6-month rolling average ($P_{\mathrm{RA6}}$) was optimal for the Blanco basin. For the Bexar basin, including rolling-average $P$ did not improve prediction accuracy; therefore, it was excluded. Among the six SPEI accumulation windows evaluated, the highest prediction accuracy was achieved using 3-, 6-, 9-, and 12-month for the Bexar and Nueces basins; 3-, 6-, and 9-month for the Blanco and Sabinal basins; 6-, 9-, and 12-month for the Cibolo and Frio basins; and 3- and 6-month for the Seco-Hondo basin. Although the 18- and 24-month SPEI accumulation windows were included to capture the effects of prolonged droughts, shorter accumulation windows of 12 months or less (SPEI-3, SPEI-6, SPEI-9, and SPEI-12) consistently yielded higher predictive performance. This finding suggests that recharge responds primarily to seasonal-to-annual moisture anomalies, and that the effects of multiyear severe droughts, such as those of the 1950s, the 2010s, and the ongoing drought that began in 2022, are adequately captured by persistently negative SPEI values at these shorter windows. The reduced feature sets selected for each subbasin following feature engineering are summarized in Table~\ref{tab:features}.  

\begin{table}[!htbp]
\centering
\caption{AI modeling features and their counts for each basin. The `$P$ lags' column reports the number of lag features, with the monthly precipitation lag in parentheses. The `$P_{RA}$' column reports the number of rolling-average features, with the rolling-average precipitation window in parentheses. The `SPEI' column reports the number of drought index features, with the accumulation windows in braces. Bexar is the only basin for which rolling-average features were disabled. Total feature counts include the two global seasonal encoding variables. }


\label{tab:features}
\resizebox{\textwidth}{!}{%
\begin{tabular}{lcccccccc}
\toprule
Basin &
\makecell{Number of\\Subbasins} &
\makecell{Precipitation\\($P$)} &
\makecell{Precipitation\\Lags ($P$ lags)} &
\makecell{Rolling Window\\for $P$ ($P_{RA}$)} &
\makecell{Temperature Range\\(T\textsubscript{max} -- T\textsubscript{min})} &
\makecell{Seasons\\(Sin/Cos)} &
\makecell{SPEI Accumulation\\Windows} &
\makecell{Total\\Features} \\
\midrule
Blanco     & 8 & 8 & 32 (lag-4) & 8 (roll-6)   & 8 & 2 & 24 \{3, 6, 9\}     & 82 \\
Cibolo     & 8 & 8 & 16 (lag-2) & 8 (roll-3)   & 8 & 2 & 24 \{6, 9, 12\}    & 66 \\
Bexar      & 8 & 8 & 16 (lag-2) & 0 (disabled) & 8 & 2 & 32 \{3, 6, 9, 12\} & 66 \\
Seco-Hondo & 9 & 9 & 18 (lag-2) & 9 (roll-3)   & 9 & 2 & 18 \{3, 6\}        & 65 \\
Sabinal    & 5 & 5 & 20 (lag-4) & 5 (roll-3)   & 5 & 2 & 15 \{3, 6, 9\}     & 52 \\
Frio       & 8 & 8 & 16 (lag-2) & 8 (roll-3)   & 8 & 2 & 24 \{6, 9, 12\}    & 66 \\
Nueces     & 9 & 9 & 18 (lag-2) & 9 (roll-3)   & 9 & 2 & 36 \{3, 6, 9, 12\} & 83 \\
\bottomrule
\end{tabular}%
}
\end{table}
Basin-specific features listed in Table~\ref{tab:features} were retained unchanged throughout Phase 2, with the exception of the Sabinal basin during Stage 1, where five additional numerical experiments were conducted to re-evaluate the SPEI accumulation windows, precipitation lags, rolling-average window, and cross-validation scoring settings. The results of this analysis are presented along with the Sabinal Phase 2 results in Section~\ref{results}.

\paragraph{ERT Baseline Model (Phase 1 – Step 1)}
\label{sec:ERT_Baseline}
\mbox{}

The ERT model was trained using the final feature set (Table~\ref{tab:features}) to establish a baseline for monthly aquifer recharge prediction. Model hyperparameters, including the number of trees, maximum depth, minimum number of samples per split and leaf nodes, the fraction of features considered at each split, and the bootstrap sample fraction, were optimized using grid search with five-fold time-series cross-validation to preserve temporal structure of the data.

For basins with a small fraction of monthly zero-recharge events (Blanco, Cibolo, Frio, Nueces, Seco-Hondo), recharge was modeled directly without transformation, and hyperparameters were tuned to maximize $R^2$. For basins with a large fraction of zero or near-zero monthly recharge values, a log(1+y) transformation was applied to the target recharge variable prior to model fitting to reduce skewness. Predictions were subsequently back-transformed to the original scale for evaluation and reporting. For these basins, hyperparameter tuning was based on mean absolute error (MAE) in the original units, because $R^2$ could be unreliable when zero or near-zero values constitutes a substantial proportion of the target variable (e.g., >10\%). The choice of hyperparameter optimization metrics affected only the tuning process. Model performance was subsequently evaluated on the test data using $R^2$, RMSE, and MAE. Because these metrics showed consistent performance trends across all basins, $R^2$ was selected as the primary metric for reporting, providing a reliable and representative summary of overall model performance.

Model performance was evaluated using three overall metrics, including $R^2$, RMSE, and MAE, along with two tail-specific metrics that assess the predictive performance for high-recharge events

\begin{equation}
\mathrm{Tail}R^2(q) = R^2\left( y_{\mathrm{test}}\left[ y_{\mathrm{test}} \geq \tau_q \right],\; \hat{y}\left[ y_{\mathrm{test}} \geq \tau_q \right] \right)
\label{eq:tailr2}
\end{equation}
where $q = \mathrm{P90}$ and $q = \mathrm{P95}$ represent the 90\textsuperscript{th} and 95\textsuperscript{th} percentiles,$\tau_q$ denotes the $q$-th quantile of historical recharge values within each test split for all the basins except the Bexar basin. For the Bexar basin, where recharge was zero 42.5\% of test months, $\tau_q$ was determined from the training dataset to maintain a consistent tail threshold across splits. Hyperparameters remained unchanged in subsequent steps to isolate the effect of synthetic sample augmentation.

\paragraph{Conditional Diffusion Model (Phase 1 – Step 2)}
\label{subsubsection:ddpm}
\mbox{}

To address the sparsity of high-recharge events ($\geq$P90) in the ERT baseline training dataset, a conditional Denoising Diffusion Probabilistic Model (DDPM) \citep{Ho2020} was used to generate synthetic high-recharge samples for seed months associated with upper-tail recharge events in the original training dataset, conditioned on their feature vectors. 

A DDPM learns the conditional distribution $p(y \mid X)$ of recharge by progressively adding noise to recharge values in the training dataset and learning to reverse the process. Once trained, the model can generate new high-recharge samples by starting from random noise and iteratively denoising it while conditioning on the corresponding hydroclimatic feature set. Subsequently, by augmenting the underrepresented high-recharge data with these synthetic high-recharge samples, the approach improves the balance between high- and low-recharge events in the training dataset, thereby reducing potential bias toward more frequently observed low-recharge events.

All recharge values are represented in Yeo--Johnson-transformed space \citep{yeo2000} during the diffusion and denoising processes to reduce skewness and compress extreme values, thereby enhancing numerical stability. The transformation is applied once to the raw target values before model training, and the corresponding inverse transformation is applied only to the model outputs to recover predictions in the original units. For the Bexar and Sabinal basins, which have the highest frequencies of zero-recharge months (Table~\ref{tab:recharge_stats}), a $\log(1+y)$ transformation was applied before the Yeo--Johnson transformation, where $y$ is monthly recharge; the two transformations were inverted in reverse order to recover the original units. Conceptual illustrations of the forward and reverse diffusion processes are provided in Supplementary Figures~S1 and S2.

In the forward conditional diffusion process, defined as a fixed Markov chain, transformed original recharge values, $y_0$, in the training dataset, are progressively perturbed by adding Gaussian noise over T diffusion steps for all recharge events. The noise level at each diffusion step is governed by a linear noise schedule:

\begin{equation}
y_t = \sqrt{\bar{\alpha}_t} \cdot y_0 + \sqrt{1 - \bar{\alpha}_t} \cdot \varepsilon, \qquad \varepsilon \sim \mathcal{N}(0, I)
\label{eq:forward}
\end{equation}
where $\bar{\alpha}_t = \prod_{s=1}^{t} (1 - \beta_s)$ is the cumulative signal-retention factor, and $\beta_t$ increases linearly from $\beta_1 = 10^{-4}$ to $\beta_T = 0.02$,controlling the rate at which the original recharge data were progressively perturbed by Gaussian noise over the diffusion steps. Here, ‘linear’ refers to the noise variance schedule rather than the diffusion process itself. 

At the early diffusion steps, the perturbation is small, allowing most of the original recharge value to be retained. As t approaches T, progressively more noise is added and the information contained in the original recharge value is gradually diminished. At t=T, $\bar{\alpha}_T \approx 0$ such that  $y_T$ approaches standard Gaussian noise and becomes effectively independent of the original recharge value y0. In this analysis, the number of diffusion steps was set to T = 200, which provided the best validation performance while maintaining computational efficiency. Increasing T beyond 200 increased the computational cost of training without yielding further improvements in model performance. 

To reverse the foreward process, a denoising Conditional Multilayer Perceptron (CMLP), $\hat{\varepsilon}$,  was implemented to predict the noise component added to the recharge values at each diffusion step t ($t \leq T$), conditioned on the corresponding feature set:
\begin{equation}
\hat{\varepsilon} = \mathrm{CMLP}_{\theta}(x, y_t, t)
\label{eq:denoiser}
\end{equation}
The network takes as input the concatenation of the scaled feature vector x, the noisy recharge values $y_t$,  and a 32-dimensional sinusoidal timestep embedding. During training, each month's recharge value is perturbed to a randomly sampled diffusion step t, and the CMLP is trained on the resulting noisy values, that month's feature vector, and the timestep embedding, using all training months. 

The resulting input is processed through three hidden layers, each containing 256 units with SiLU activation functions. Dropout (p = 0.10) is applied after the first two hidden layers to improve regularization. The network outputs a single scalar, which is the predicted noise component. This CMLP is the Phase 1 baseline denoising architecture. A comparison of five denoising architectures, including this baseline, is conducted in Phase 2 Stage 3 Section~\ref{subsubsection:arch_comparison} and and reported in Section~\ref{NeuralNetworkcomp}.

The CMLP model was trained by minimizing the mean-squared-error loss between predicted and actual noise across all training months ($\mathcal{L} = \lVert \varepsilon - \hat{\varepsilon} \rVert^2$) using the AdamW optimizer with a batch size of 128 for 800 epochs, gradient clipping at max norm 1.0, learning rate $\in [5 \times 10^{-4},\, 1.3 \times 10^{-3}]$, and weight decay $\in [1 \times 10^{-4},\, 1 \times 10^{-3}]$. The models were tuned separately for each basin in Phase 1, some parameters further adjusted for some basins during Phase 2 stage 1 (Section~\ref{subsubsection:stage1}).  All scalers and transformation parameters were fitted exclusively on the training data to prevent data leakage. The model checkpoint with the lowest validation loss was selected as the final model. The trained CMLP is then used to generate synthetic samples through reverse diffusion. 

\paragraph{Band-Targeted Synthetic Generation (Phase 1 – Step 3)}
\label{subsubsection:band_trageted}
\mbox{}

Using the conditional DDPM trained as described in Section~\ref{subsubsection:ddpm}, synthetic recharge samples were generated through reverse diffusion, focusing on the sparse upper-tail percentile bands that were underrepresented in the baseline ERT model. The training period months were partitioned into percentile bands based on the historical recharge values. For each band, K synthetic samples were generated for each seed month, with P80-P90 classified as high, P90-P95 as very high, P95-P98 as extreme, and P98-P100 as the most extreme.

\begin{figure}[ht]
    \centering
    \includegraphics[width=1.0\linewidth]{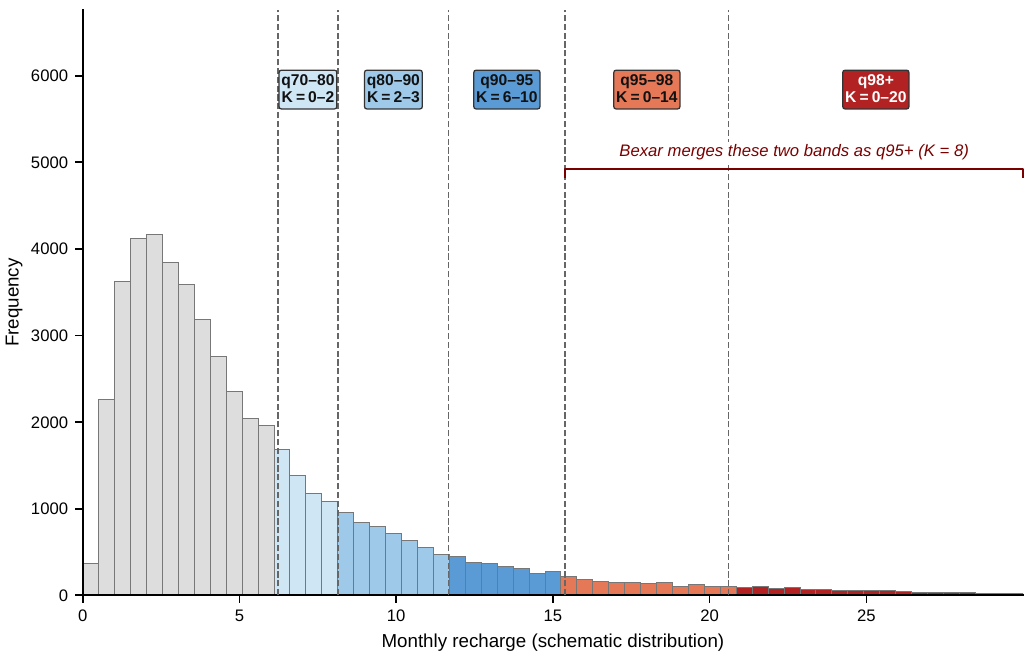}
    \caption{Band-targeted synthetic sample generation schematic. The right-skewed recharge distribution is partitioned into five non-overlapping quantile bands (q70–80, q80–90, q90–95, q95–98, q98+). Within each band, K synthetic samples are drawn per seed month, with K increasing toward the data-scarce upper tail. The K ranges shown above each band span all seven basins (a band labelled 0–K is not used by every basin). For Bexar, the q95–98 and q98+ bands are merged into a single q95+ band with K = 8.}
    \label{fig:Schematic}
\end{figure}

The value of K was tuned separately for each basin in Phase 1, with initial values ranging from 2 to 20 across the seven basins. Smaller K values were assigned to lower percentile bands, while larger K values were assigned to higher percentile bands Figure~\ref{fig:Schematic}. Two basins deviated from this four-band scheme: Bexar used a shifted percentile band (q70–80, q80–90, q90–95, q95+), extending augmentation to a lower percentile bin, while Sabinal used only three bands (q80–90, q90–95, q98+), omitting the q95–98 band. These two basins exhibited the highest frequency of no-recharge events, occurring in more than 10\% of months.

\noindent \textbf{Reverse diffusion sampling}. For each seed month falling within a specific historical high-recharge percentile band in the training dataset, K synthetic samples were generated using the CMLP, starting from K independent Gaussian noise samples and iteratively applying the reverse update for t = T, $T-1, \ldots, 1$:
\begin{equation}
y_{t-1} = \frac{1}{\sqrt{\alpha_t}} \left( y_t - \frac{\beta_t}{\sqrt{1 - \bar{\alpha}_t}} \, \hat{\varepsilon} \right) + \sqrt{\beta_t} \cdot z
\label{eq:reverse}
\end{equation}
where $\hat{\varepsilon}$ is the CMLP’s noise prediction conditioned on the climate features Section~\ref{subsubsection:ddpm}; $\alpha_t$, $\beta_t$, and $\bar{\alpha}_t$ follow the forward schedule; and $z \sim \mathcal{N}(0, I)$ for $t > 1$, with $z = 0$ at the final step ($t = 1$). 

For each percentile band, the number of synthetic samples generated per seed month, $K$, was varied from 2 to 20. For each value of $K$, the generated samples were collapsed into a single representative sample per seed month, and the ERT model was trained on the real data augmented with these collapsed synthetic samples. The value of $K$ yielding the highest predictive performance was then selected.

\noindent \\textbf{Percentile collapse}. The K samples generated for each seed month were collapsed to a single high-recharge sample. This was accomplished by iteratively training the baseline ERT model, incorporating the nth percentile synthetic sample from the K samples generated within a given high-recharge band for each subbasin, and then evaluating the predictive accuracy of the model on the test data.  The nth percentile that yielded the highest predictive accuracy was selected for each basin and used to represent the single high-recharge sample for each seed month across all percentile bands. Only one synthetic data sample was generated for each seed month to avoid overpopulating the training dataset with high recharge events. 

Two safeguards were applied to ensure that generated recharge values remained physically realistic: (1) a basin-specific upper limit, defined as a multiple of the maximum observed recharge in the training data, constrained unrealistically high values, and (2) negative recharge values were set to zero. The upper-limit multiplier was tuned separately for each basin and ranged from 1.5 to 1.8 across the basins; however, its effect on the model performance was negligible.

\paragraph{Augmented ERT Evaluation (Phase 1 – Step 4)}
\label{subsubsection:Augmented_ERT}
\mbox{}

The baseline ERT model was retrained using the original training data augmented with the percentile band-targeted high-recharge samples generated in Step 3, along with their corresponding features sets. These samples were used only for training and were excluded from the validation and test datasets. Predictive performance was evaluated using three metrics (R$^2$, RMSE, MAE) and two right-tail metrics ($R^2_{\mathrm{tail}}$) at the 90\textsuperscript{th} and 95\textsuperscript{th} percentiles.

\paragraph{SHAP Interpretability Analysis (Phase 1 – Step 5)}
\label{subsubsection:SHAP_Int}
\mbox{}

To interpret the ERT model's recharge predictions, the model was coupled with the SHAP (SHapley Additive exPlanations) method \cite{lundbergLocalExplanationsGlobal2020} to quantify the importance of individual features associated with each subbasin in predicting basin-average recharge and to assess how changes in feature values influenced model predictions. Subbasin-level contributions to basin-average recharge were quantified by summing the mean absolute SHAP values of all features associated with each subbasin within a given basin and then ranking the sums.

\noindent \subsection{Phase 2: Automated Experimentation Protocol} 

Phase 1 established a functional ERT–diffusion pipeline for each basin under a fixed set of parameter settings, a single random seed, and a single denoising architecture. This raised three questions: (1) were the selected augmentation hyperparameters near-optimal; (2) was the observed improvement robust across random seeds; and (3) was the default three-layer CMLP denoiser the best choice among plausible alternatives? 
Phase 2 addresses these questions through a three-stage protocol driven by an agentic-AI ‘autoresearch' framework \cite{karpathy2026autoresearch}. In this framework, an autonomous runner,driven by a large language model agent, designs, executes, and evaluates numerical experiments, and then proposes the next configuration based on prior results rather than relying on a fixed grid search or manual tuning. Stage 1 (hyperparameter optimization) explores the augmentation parameter space. Stage 2 evaluates seed stability by re-running the Stage~1 winner across multiple random seeds, with a supplementary re-optimization stage (Stage 2a) triggered only when excessive seed-to-seed dispersion or a below baseline mean performance is observed. Stage~3 evaluates architectural sensitivity by replacing the CMLP denoiser with alternative networks. All three stages in Phase~2 were applied to every basin while Stage~2a was invoked selectively based on the diagnostics from Stage~2.

\setcounter{secnumdepth}{4}
\renewcommand{\theparagraph}{\thesubsubsection.\arabic{paragraph}}

\noindent \subsubsection{Agentic AI Hyperparameter Optimization (Phase 2 – Stage 1)} 
\label{subsubsection:stage1}


Stage 1 comprised a structured 50-experiment search over diffusion- and augmented data-related hyperparameters (the collapse percentile (nth), the number of samples per band (K), the cap multiplier, and the DDPM learning rate, weight decay, batch size, and number of epochs). Across all basins, candidate configurations were ranked by a single scalar tuning objective computed on the test dataset through

\begin{equation}
\varphi = 0.30\, R^2 + 0.30\, R^2_{\mathrm{tail},\mathrm{P90}} + 0.40\, R^2_{\mathrm{tail},\mathrm{P95}}
\label{eq:composite}
\end{equation}
with weights chosen to emphasize fidelity in the uppermost tail. $\varphi$ was used exclusively as the internal search objective, while the results reported in Section 4 are based on the individual metrics ($R^2$, RMSE, MAE, $R^2_{\mathrm{tail}}$). The search followed a three-phase protocol: (1) single-parameter exploration (15 numerical experiments), (2) evaluation of pre-specified multi-parameter combinations drawn from earlier pipeline iterations for the same basin (10 numerical experiments), and (3) fine-grained refinement around the best configuration identified to that point (25 numerical experiments). A keep threshold of 0.005 in $\varphi$ was applied throughout to prevent the accumulation of noise-level changes. 

Within this standardized protocol, the tunable parameter set, the starting configuration, and the parameters held fixed and excluded from the search were basin-specific, informed by each basin’s Phase 1 diagnostics and findings from earlier pipeline iterations.  Parameters previously identified as having negligible influence for a particular basin were held fixed rather than tuned. For the Sabinal basin, the search additionally included feature engineering choices, such as precipitation lags, rolling-average lengths, SPEI accumulation windows, and the ERT cross-validation scoring criterion. The autoresearch runner programmatically executed all 50 numerical experiments per basin, logged every trial, and identified the Stage 1 winning configuration for evaluation in Stage 2.

\noindent \subsubsection{Seed Stability Analysis (Phase 2 – Stage 2)} 
\label{seedstability}

For each basin, the Stage 1 winning configuration was re-run across 15 fixed random seeds [42, 123, 256, 456, 789, 999, 1234, 2024, 2025, 2026, 3000, 4000, 5000, 6789, 7777]. Seed-level metrics ($R^2$, $R^2_{\mathrm{tail},\mathrm{P90}}$, $R^2_{\mathrm{tail},\mathrm{P95}}$) were summarized as mean ± standard deviation, and the augmented mean for each metric was compared against the corresponding Phase 1 baseline ERT model value. A configuration was considered stable and improving when its 15-seed mean exceeded the baseline on all three metrics with low seed-to-seed dispersion.

Stage 2a was invoked only when the Stage 2 diagnostics identified one of two issues: higher seed-to-seed dispersion or an augmented 15-seed mean below the Phase 1 baseline ERT model on any of the three metrics. When excessive seed-to-seed dispersion was the primary concern, the autoresearch runner optimized a stability-adjusted objective ($\beta = \varphi_{\mu} - 1.5\,\varphi_{\sigma}$, where $\beta$ is the stability score, and $\varphi_{\mu}$ and $\varphi_{\sigma}$ are the mean and standard deviation of $\varphi$ across the seeds), using a shorter 7-seed screening stage to discard unpromising candidates before full 15-seed confirmation. When the concern was whether the candidate metrics in Stage 2 underperformed relative to Phase 1 baseline on three metrics, a targeted set of configurations derived from the Stage 2 diagnostics was evaluated directly at the full 15-seed resolution. In both variants, the fixed 15-seed set was retained for final evaluation, and a candidate was retained only if it improved the relevant objective by at least 0.005.

\noindent \subsubsection{Neural Network Architecture Comparison (Phase 2 – Stage 3)} 
\label{subsubsection:arch_comparison}

Stage 3 compared five denoising network architectures using the latest Phase 2 winning configuration for each basin (i.e., Stage 2 winner, or where applicable, the Stage 2a winner) and a single representative seed. The representative random seed was selected, as a seed whose $\varphi$ was closest to the corresponding 15-seed mean from the preceding stage. The architectures evaluated were: (1) CMLP3, the baseline three-layer CMLP described in Section~\ref{subsubsection:ddpm}; (2) MLP\_residual, an MLP incorporating a skip connection after the second layer; (3) LSTM, a two-layer Long Short-Term Memory network that treats input features as a sequence; (4) CNN\_1D, a one-dimensional convolution network with 128 filters and a kernel size of 3 followed by adaptive pooling; and (5) Transformer, a two-layer encoder with four attention heads and chunk-based feature embedding.  As in the preceding stages, $\varphi$ was used as an internal selection objective. The comparison of the five architectures is reported in Section~\ref{NeuralNetworkcomp} using the individual test-period metrics ($R^2$, $R^2_{\mathrm{tail},\mathrm{P90}}$, $R^2_{\mathrm{tail},\mathrm{P95}}$), rather than the composite $\varphi$.

\noindent \section{Results}
\label{results}

\noindent \subsection{Critical Finding 1: Effectiveness of Phase 1 Synthetic Augmentation} 

Table 3 presents Phase 1 results for all basins, comparing the baseline ERT trained exclusively on the historical hydroclimate data (Step 1) with the ERT trained on an augmented data consisting of historical hydroclimate data and diffusion-generated synthetic upper-tail recharge samples (Step 4). Phase 1 used a generalized diffusion framework, including the network architecture, sampling parameters, and targeted band structure, with basin-specific adjustments refined through manual iteration. The results provided a baseline reference for assessing the gains achieved through the systematic agentic AI-optimization conducted in Phase 2 (Section 4.2).

\begin{table}[!htbp]
\centering
\caption{Phase 1 comparison of ERT predictive performance over the test period (2005–2023), after training on the baseline (base) and augmented (Aug) datasets. All metrics are computed on the test data. $\Delta$ denotes the change in the model performance after training on the baseline data, compared to training on the augmented dataset.}
\label{tab:performance}
\resizebox{\textwidth}{!}{%
\begin{tabular}{lccccccccc}
\toprule
 & \multicolumn{3}{c}{$R^2$} & \multicolumn{3}{c}{$R^2_{\mathrm{tail},\mathrm{P90}}$} & \multicolumn{3}{c}{$R^2_{\mathrm{tail},\mathrm{P95}}$} \\
\cmidrule(lr){2-4} \cmidrule(lr){5-7} \cmidrule(lr){8-10}
Basin & Base & Aug & $\Delta$ & Base & Aug & $\Delta$ & Base & Aug & $\Delta$ \\
\midrule
Bexar      & 0.41 & 0.34    & $-0.07$ & 0.51 & 0.53    & $+0.02$ & 0.33    & 0.35    & $+0.02$ \\
Blanco     & 0.59 & 0.54    & $-0.05$ & 0.28 & 0.32    & $+0.03$ & $-0.32$ & $-0.25$ & $+0.08$ \\
Cibolo     & 0.41 & $-0.57$ & $-0.98$ & 0.42 & $-1.44$ & $-1.86$ & 0.18    & $-2.57$ & $-2.74$ \\
Frio       & 0.77 & 0.76    & $-0.01$ & 0.56 & 0.65    & $+0.09$ & 0.09    & 0.49    & $+0.41$ \\
Nueces     & 0.80 & 0.81    & $+0.01$ & 0.58 & 0.61    & $+0.03$ & 0.45    & 0.48    & $+0.03$ \\
Sabinal    & 0.75 & 0.76    & $+0.01$ & 0.38 & 0.47    & $+0.10$ & $-0.38$ & 0.20    & $+0.59$ \\
Seco-Hondo & 0.82 & 0.78    & $-0.04$ & 0.72 & 0.66    & $-0.05$ & 0.50    & 0.47    & $-0.02$ \\
\bottomrule
\end{tabular}%
}
\end{table}

Two notable findings emerged from the Phase 1 default augmentation results. First, $R^2_{\mathrm{tail},\mathrm{P95}}$ improved in five of the seven basins, indicating that conditional diffusion-based augmentation improved representation of upper-tail recharge events in the training data, even before systematic optimization in Phase~2. The largest improvement was observed for the Sabinal basin, where $R^2_{\mathrm{tail},\mathrm{P95}}$ increased from $-0.38$ to $0.20$ ($\Delta\mathrm{P95} = +0.59$), and in the Frio basin, where it increased from $0.09$ to $0.49$ ($\Delta\mathrm{P95} = +0.41$). The improvement in the Sabinal basin was particularly notable, as $R^2_{\mathrm{tail},\mathrm{P95}}$ transitioned from a negative value, indicating performance worse than the mean-prediction baseline, to a positive value, indicating improved explanatory power for upper-tail observations at the 95\textsuperscript{th} percentile. 

Second, the ERT model trained on the augmented data for the Cibolo basin under Phase~1 settings exhibited substantial degradation in predictive performance. Specifically, $R^2$ decreased from 0.41 to $-0.57$, while $R^2_{\mathrm{tail},\mathrm{P95}}$ decreased from 0.18 to $-2.57$. This pronounced degradation underscores the need for basin-specific, constrained optimization, as implemented in Phase 2.

\noindent \subsection{Critical Finding 2: Phase 2 Agentic AI Optimization} 

The second major finding relates to the added value of the multi-stage Phase 2 optimization protocol. Table 4 presents the progression from Phase 1 augmented model results to Phase 2 Stage 1, where the agentic hyperparameter search identified the best-performing configuration from a single random seed.

\begin{table}[!htbp]
\centering
\caption{Phase~2 Stage~1 (S1) single-seed agentic AI search results compared with Phase~1 (P1) augmented data performance on the test period (2005--2023). $\Delta R^2$, $\Delta\mathrm{P90}$, and $\Delta\mathrm{P95}$ denote changes from Phase~1 to Phase~2 Stage~1. Multi-seed reproducibility is reported in Table~\ref{tab:stage2}.}
\label{tab:phase_comparison}
\resizebox{\textwidth}{!}{%
\begin{tabular}{lccccccccc}
\toprule
 & \multicolumn{3}{c}{$R^2$} & \multicolumn{3}{c}{$R^2_{\mathrm{tail},\mathrm{P90}}$} & \multicolumn{3}{c}{$R^2_{\mathrm{tail},\mathrm{P95}}$} \\
\cmidrule(lr){2-4} \cmidrule(lr){5-7} \cmidrule(lr){8-10}
Basin & P1 & S1 & $\Delta$ & P1 & S1 & $\Delta$ & P1 & S1 & $\Delta$ \\
\midrule
Bexar      & 0.34    & 0.31 & $-0.03$ & 0.53    & 0.67 & $+0.14$ & 0.35    & 0.54 & $+0.19$ \\
Blanco     & 0.54    & 0.52 & $-0.02$ & 0.32    & 0.44 & $+0.12$ & $-0.25$ & 0.04 & $+0.28$ \\
Cibolo     & $-0.57$ & 0.57 & $+1.14$ & $-1.44$ & 0.53 & $+1.97$ & $-2.57$ & 0.25 & $+2.81$ \\
Frio       & 0.76    & 0.77 & $+0.01$ & 0.65    & 0.67 & $+0.02$ & 0.49    & 0.54 & $+0.05$ \\
Nueces     & 0.81    & 0.83 & $+0.02$ & 0.61    & 0.71 & $+0.10$ & 0.48    & 0.68 & $+0.20$ \\
Sabinal    & 0.76    & 0.73 & $-0.02$ & 0.47    & 0.52 & $+0.04$ & 0.20    & 0.46 & $+0.26$ \\
Seco-Hondo & 0.78    & 0.82 & $+0.04$ & 0.66    & 0.74 & $+0.08$ & 0.47    & 0.59 & $+0.12$ \\
\bottomrule
\end{tabular}%
}
\end{table}

\begin{figure}[!htbp]
    \centering
    \includegraphics[width=1.0\linewidth]{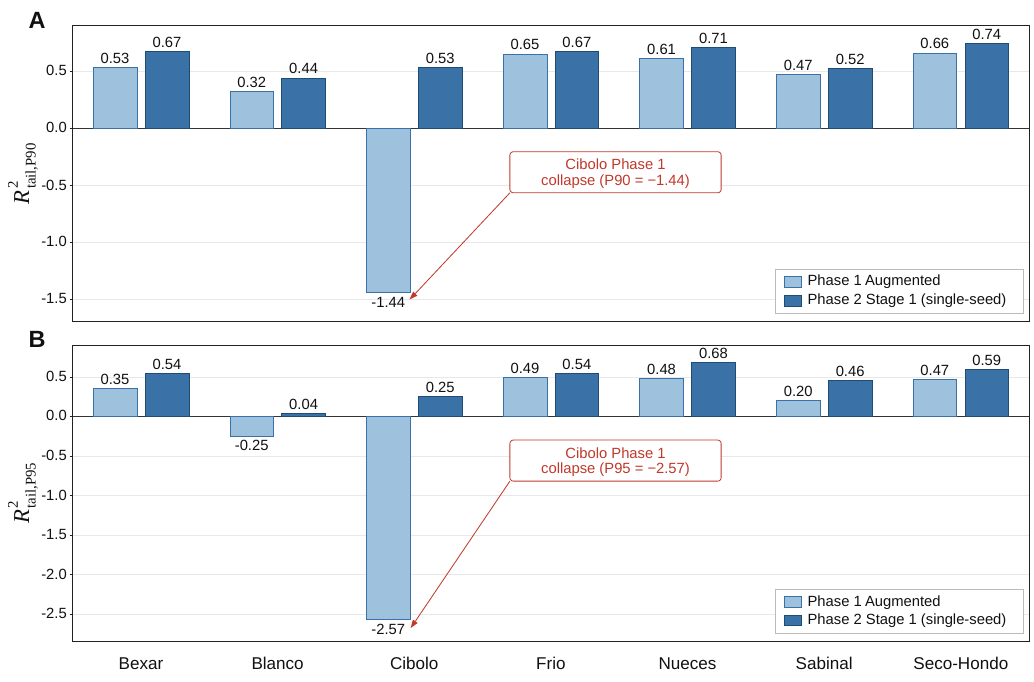}
    \caption{Phase~1 augmented versus Phase~2 Stage~1 single-seed agentic search performance across basins for (A) $R^2_{\mathrm{tail},\mathrm{P90}}$, (B) and $R^2_{\mathrm{tail},\mathrm{P95}}$. Significant Phase~1 performance decline for the Cibolo basin is annotated in both panels.}
    \label{fig:tail_improvements}
\end{figure}

Upper tail-event performance improved for all basins in Stage~1. $R^2_{\mathrm{tail},\mathrm{P90}}$ increased in every basin, with $\Delta\mathrm{P90}$ ranging from $+0.02$ (for Frio) to $+1.97$ (for Cibolo). Similarly, $R^2_{\mathrm{tail},\mathrm{P95}}$ increased across all basins, with $\Delta\mathrm{P95}$ ranging from $+0.05$ (for Frio) to $+2.81$ (for Cibolo) (Figure \ref{fig:tail_improvements}). Overall $R^2$ remained largely stable, increasing in four basins ($+1.14$ for Cibolo, $+0.04$ for Seco-Hondo, $+0.02$ for Nueces, and $+0.01$ for Frio), while declining marginally in the remaining three basins ($-0.03$ for Bexar, $-0.02$ for Blanco, and $-0.02$ for Sabinal). The pattern suggests that the agentic search successfully prioritized upper tail-event recovery while maintaining overall model fit.


The largest improvement was observed for the Cibolo basin, which recovered significantly from the Phase~1 performance collapse. $R^2_{\mathrm{tail},\mathrm{P90}}$ increased from $-1.44$ to $0.53$, $R^2_{\mathrm{tail},\mathrm{P95}}$ increased from $-2.57$ to $0.25$, and overall $R^2$ increased from $-0.57$ to $0.57$. The agentic search identified the underlying failure mode and narrowed synthetic data generation to selected high-percentile recharge bands while reducing synthetic sample volume. This constrained augmentation mitigated the signal conflict that had contributed to the Phase~1 performance collapse.

Among the basins with non-collapsed performance in Phase~1, Nueces achieved the highest Stage~1 $R^2_{\mathrm{tail},\mathrm{P95}}$, increasing from $0.48$ to $0.68$, followed by Seco-Hondo, which increased from $0.47$ to $0.59$, and Frio, which increased from $0.49$ to $0.54$. Sabinal and Blanco exhibited the largest gains relative to their more challenging starting points. Sabinal increased from $0.20$ to $0.46$ ($\Delta\mathrm{P95} = +0.26$), while Blanco improved from $-0.25$ to $0.04$ ($\Delta\mathrm{P95} = +0.28$), crossing from negative to marginally positive performance. Bexar also improved substantially, with a $\Delta\mathrm{P95}$ of $+0.19$, increasing from $0.35$ to $0.54$.

For the Sabinal basin, Stage 1 revisited the feature-engineering settings identified in Section 3.1. The SPEI accumulation window set was updated from [3, 6, 9] to [6, 9, 12], dropping the 3-month window and adding the 12-month window, while the cross-validation scoring metric was switched from MAE to R$^2$. The maximum precipitation lag of 4 and rolling-window length 3 were also evaluated but retained at their default values.

These Stage 1 results represent the best-performing configurations identified through a single-seed search. Their stability under random-seed perturbation, along with the subsequent basin-specific re-optimization conducted for three basins, is discussed in the following sections.

\noindent \subsection{Reproducibility Analysis} 

The final configurations were validated by evaluating each basin's optimized pipeline across 15 fixed random seeds. Table 5 reports 15-seed mean, $\mu$, and standard deviation, $\sigma$, for all basins in Stage 2. Three basins, including Bexar, Frio, and Seco-Hondo, triggered Stage 2a re-optimization, as described in Section~\ref{seedstability}, because their Stage 2 performance either fell below the single-seed baseline or exhibited excessive variability. The resulting Stage 2 to Stage 2a transitions are summarized in Table 6. Table 7 compares each basin's final 15-seed mean with baseline, using Stage 2 results for the four stable basins and Stage 2a results for the three re-optimized basins.

\begin{table}[!ht]
\centering
\caption{Phase~2 Stage~2 reproducibility: 15-seed $\mu \pm \sigma$ of each evaluation metric for all seven basins, prior to Round~2a re-optimization.}
\label{tab:stage2}
\begin{tabular}{lccc}
\toprule
Basin & $R^2$ ($\mu \pm \sigma$) & $R^2_{\mathrm{tail},\mathrm{P90}}$ ($\mu \pm \sigma$) & $R^2_{\mathrm{tail},\mathrm{P95}}$ ($\mu \pm \sigma$) \\
\midrule
Nueces     & $0.82 \pm 0.01$ & $0.71 \pm 0.02$ & $0.66 \pm 0.03$ \\
Seco-Hondo & $0.81 \pm 0.01$ & $0.72 \pm 0.01$ & $0.52 \pm 0.04$ \\
Frio       & $0.73 \pm 0.02$ & $0.59 \pm 0.06$ & $0.34 \pm 0.14$ \\
Bexar      & $0.28 \pm 0.04$ & $0.63 \pm 0.03$ & $0.49 \pm 0.04$ \\
Sabinal    & $0.73 \pm 0.01$ & $0.49 \pm 0.04$ & $0.26 \pm 0.09$ \\
Cibolo     & $0.54 \pm 0.03$ & $0.52 \pm 0.02$ & $0.24 \pm 0.04$ \\
Blanco     & $0.47 \pm 0.03$ & $0.36 \pm 0.06$ & $-0.08 \pm 0.13$ \\
\bottomrule
\end{tabular}
\end{table}

\begin{table}[!ht]
\centering
\caption{Phase~2 Round~2a stability optimization: Changes in 15-seed $\mu \pm \sigma$ from Stage~2 to Stage~2a for the three basins that triggered re-optimization (Bexar, Frio, Seco-Hondo).}
\label{tab:stage2a}
\resizebox{\textwidth}{!}{%
\begin{tabular}{lccc}
\toprule
Basin & \makecell{$R^2$\\(Stage~2 $\rightarrow$ Stage~2a)} & \makecell{$R^2_{\mathrm{tail},\mathrm{P90}}$\\(Stage~2 $\rightarrow$ Stage~2a)} & \makecell{$R^2_{\mathrm{tail},\mathrm{P95}}$\\(Stage~2 $\rightarrow$ Stage~2a)} \\
\midrule
Bexar      & $0.28 \pm 0.04 \rightarrow 0.33 \pm 0.03$ & $0.63 \pm 0.03 \rightarrow 0.63 \pm 0.02$ & $0.49 \pm 0.04 \rightarrow 0.50 \pm 0.03$ \\
Frio       & $0.73 \pm 0.02 \rightarrow 0.74 \pm 0.01$ & $0.59 \pm 0.06 \rightarrow 0.60 \pm 0.03$ & $0.34 \pm 0.14 \rightarrow 0.39 \pm 0.06$ \\
Seco-Hondo & $0.81 \pm 0.01 \rightarrow 0.82 \pm 0.00$ & $0.72 \pm 0.01 \rightarrow 0.74 \pm 0.01$ & $0.52 \pm 0.04 \rightarrow 0.52 \pm 0.03$ \\
\bottomrule
\end{tabular}%
}
\end{table}

\begin{table}[!ht]
\centering
\caption{Final Phase~2 results: Single-seed baseline ERT versus the 15-seed mean for the ERT model with the augmented data. Augmented model results use Stage~2 values for Blanco, Cibolo, Nueces, and Sabinal; and Stage~2a values for Bexar, Frio, and Seco-Hondo.}
\label{tab:final}
\resizebox{\textwidth}{!}{%
\begin{tabular}{lcccccc}
\toprule
Basin & $R^2_{\mathrm{base}}$ & $R^2_{\mathrm{aug}}$ (mean) & $\mathrm{P90}_{\mathrm{base}}$ & $\mathrm{P90}_{\mathrm{aug}}$ (mean) & $\mathrm{P95}_{\mathrm{base}}$ & $\mathrm{P95}_{\mathrm{aug}}$ (mean) \\
\midrule
Nueces     & 0.80 & 0.82 & 0.58 & 0.71 & 0.45    & 0.66    \\
Seco-Hondo & 0.82 & 0.82 & 0.72 & 0.74 & 0.50    & 0.52    \\
Frio       & 0.77 & 0.74 & 0.56 & 0.60 & 0.09    & 0.39    \\
Bexar      & 0.41 & 0.33 & 0.51 & 0.63 & 0.33    & 0.50    \\
Sabinal    & 0.72 & 0.73 & 0.39 & 0.49 & $-0.31$ & 0.26    \\
Cibolo     & 0.41 & 0.54 & 0.42 & 0.52 & 0.18    & 0.24    \\
Blanco     & 0.59 & 0.47 & 0.28 & 0.36 & $-0.32$ & $-0.08$ \\
\bottomrule
\end{tabular}%
}
\end{table}

Figures 6–12 present the USGS-estimated recharge versus AI-predicted recharge time series for each basin. Each figure includes (a) the full test-period, comparing USGS-estimated recharge with predictions from the baseline ERT (no data augmentation) and the final predictions from the ERT model with the augmented data, and (b) a tail-focused view that compresses non-tail months and explicitly marks the P90 and P95 thresholds. This focused view highlights the model performance for upper-tail recharge events.


\begin{figure}
    \centering
    \includegraphics[width=1\linewidth]{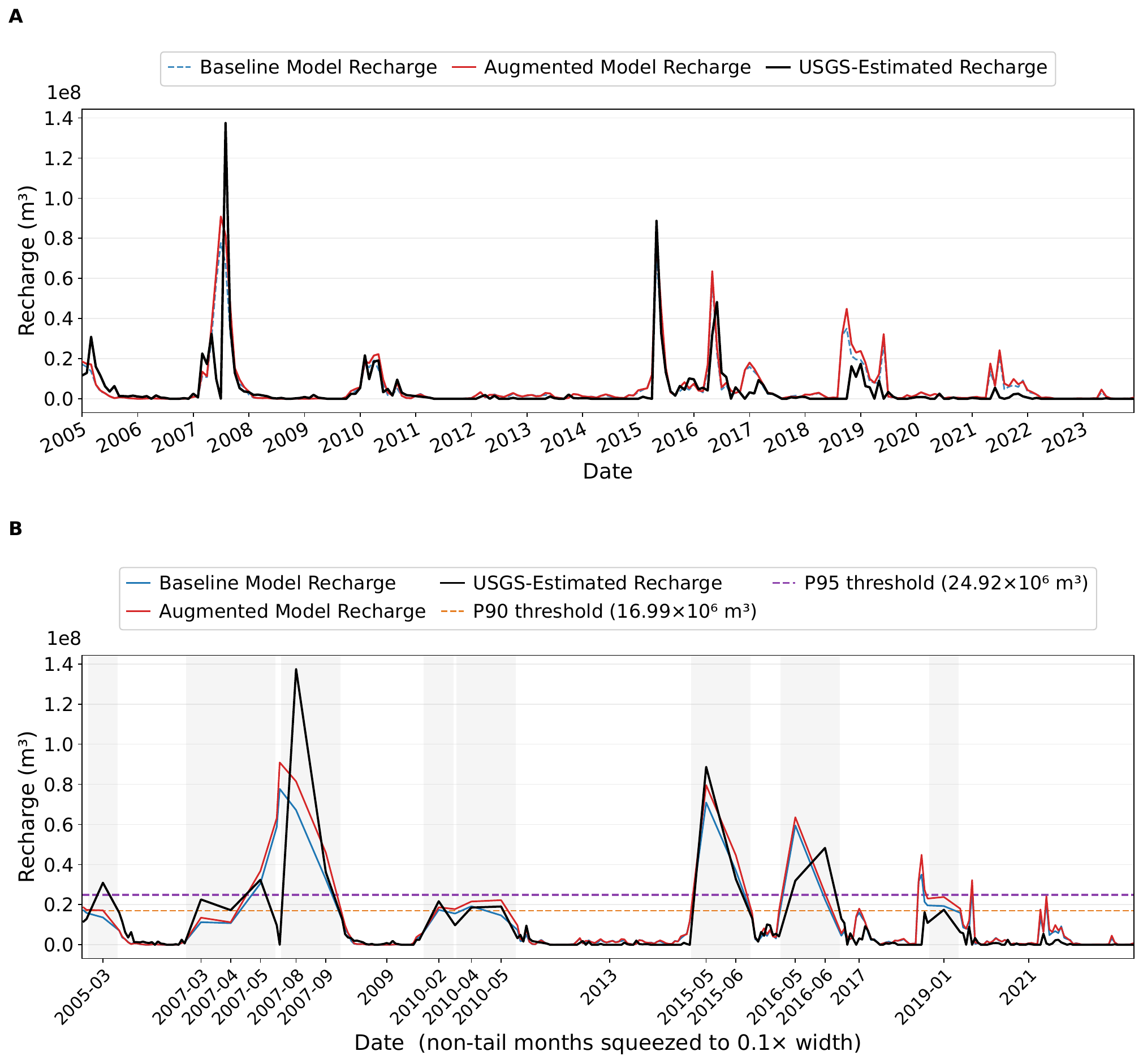}
    \caption{Comparison of recharge estimates for the Bexar basin over the 2005–2023 test period: USGS-estimated recharge, baseline ERT predictions, and the final augmented ERT predictions from the 15-seed ensemble. (A) Full test-period recharge time series, (B) Upper tail recharge-focused time series view with P90 and P95 exceedance thresholds marked for reference.}
    \label{fig:placeholder}
\end{figure}

\begin{figure}
    \centering
    \includegraphics[width=1\linewidth]{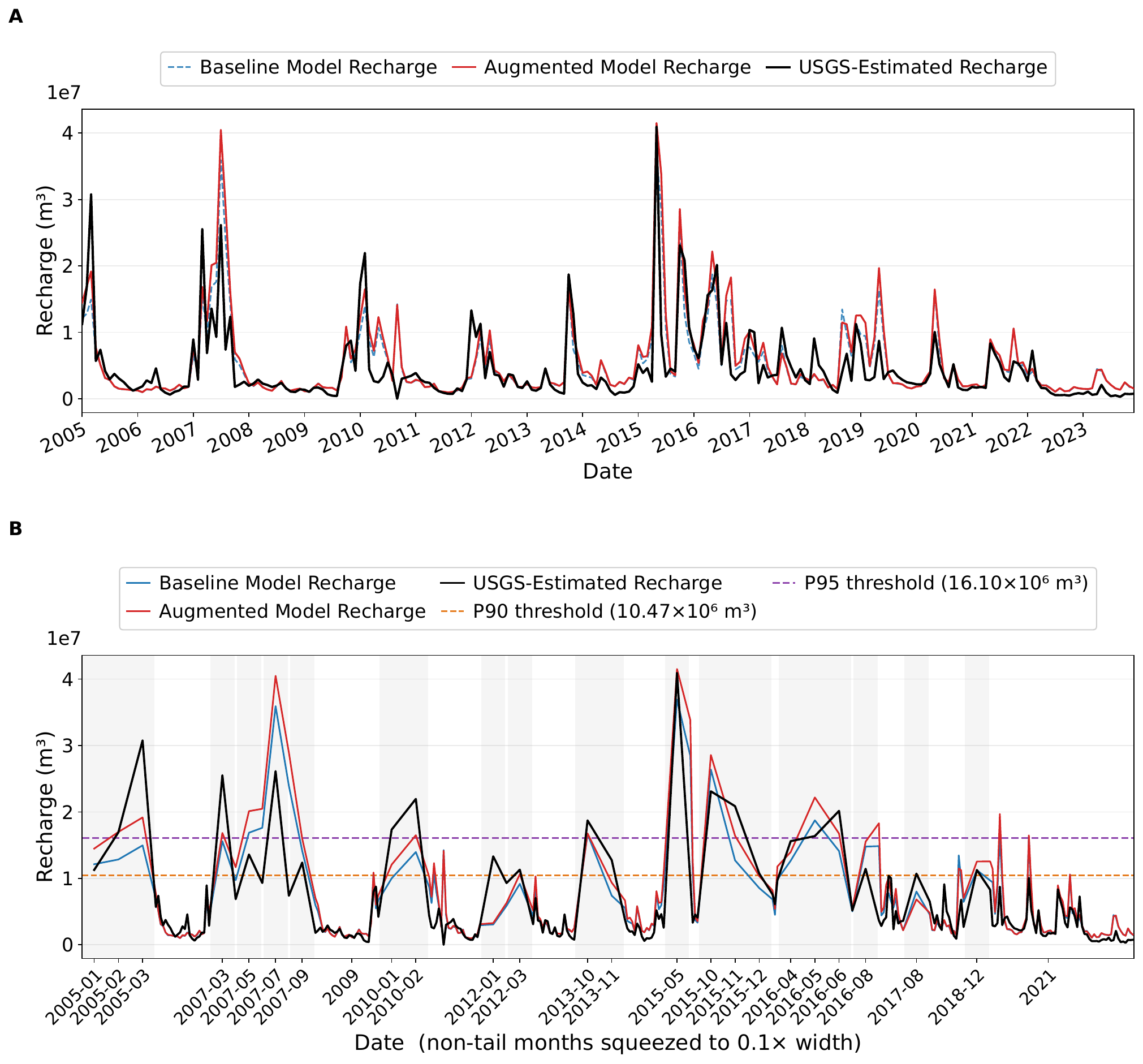}
    \caption{Comparison of recharge estimates for the Blanco basin over the 2005–2023 test period: USGS-estimated recharge, baseline ERT predictions, and the final augmented ERT predictions from the 15-seed ensemble. (A) Full test-period recharge time series, (B) Upper tail recharge-focused time series view with P90 and P95 exceedance thresholds marked for reference.}
    \label{fig:placeholder}
\end{figure}

\begin{figure}
    \centering
    \includegraphics[width=1\linewidth]{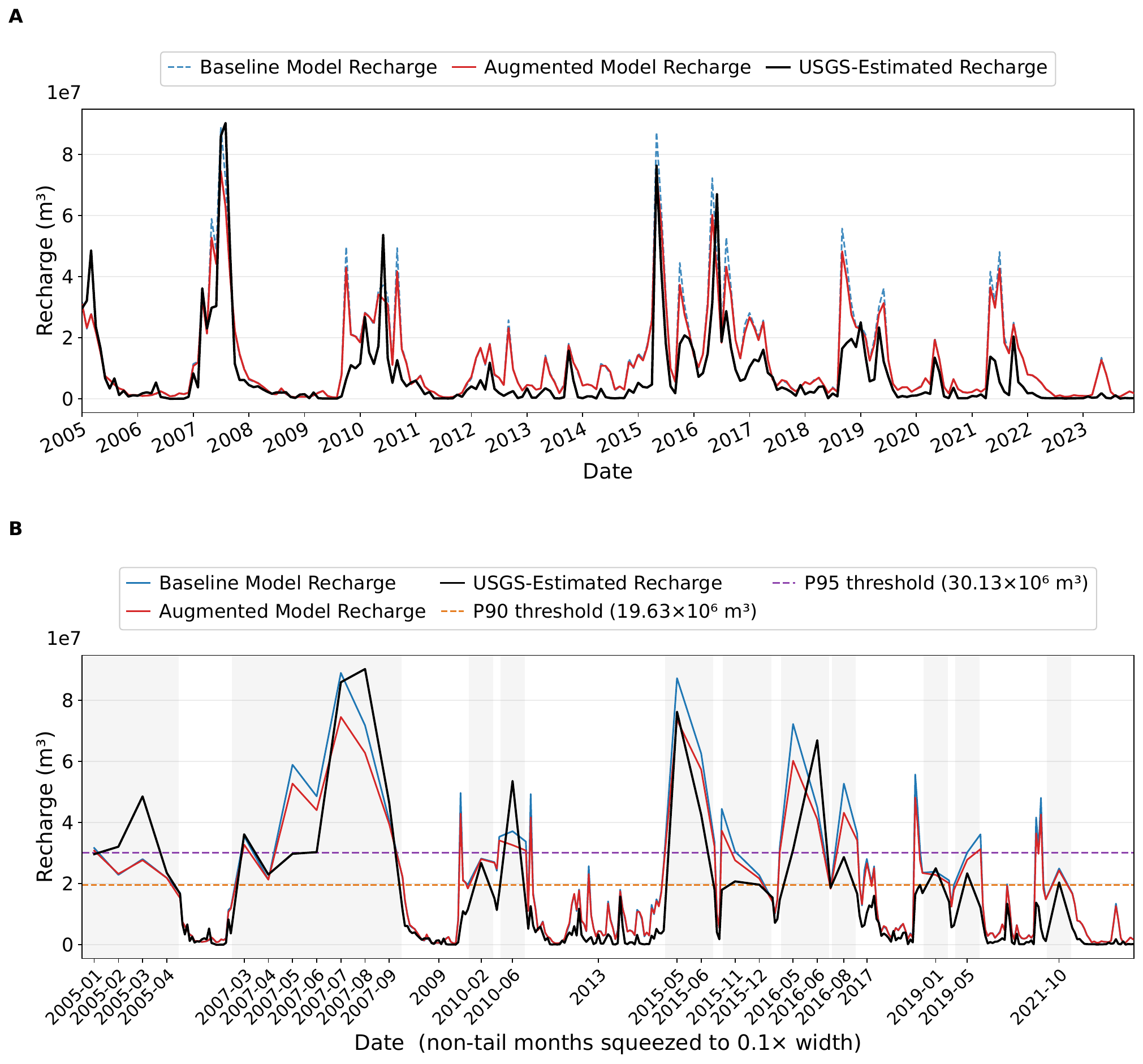}
    \caption{Comparison of recharge estimates for the Cibolo basin over the 2005–2023 test period: USGS-estimated recharge, baseline ERT predictions, and the final augmented ERT predictions from the 15-seed ensemble. (A) Full test-period recharge time series, (B) Upper tail recharge-focused time series view with P90 and P95 exceedance thresholds marked for reference.}
    \label{fig:placeholder}
\end{figure}


\begin{figure}
    \centering
    \includegraphics[width=1\linewidth]{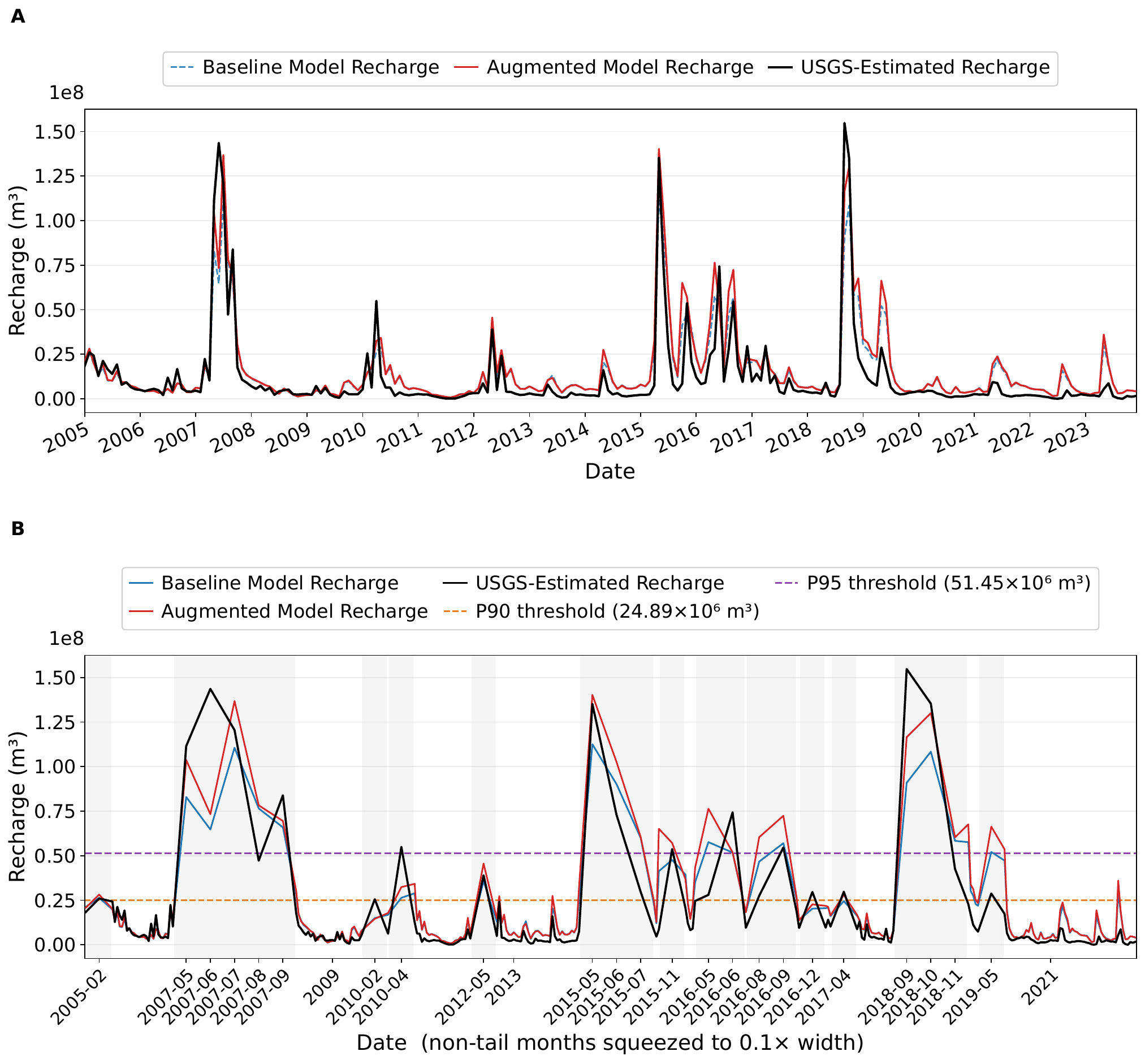}
    \caption{Comparison of recharge estimates for the Frio basin over the 2005–2023 test period: USGS-estimated recharge, baseline ERT predictions, and the final augmented ERT predictions from the 15-seed ensemble. (A) Full test-period recharge time series, (B) Upper tail recharge-focused time series view with P90 and P95 exceedance thresholds marked for reference.}
    \label{fig:placeholder}
\end{figure}


\begin{figure}
    \centering
    \includegraphics[width=1\linewidth]{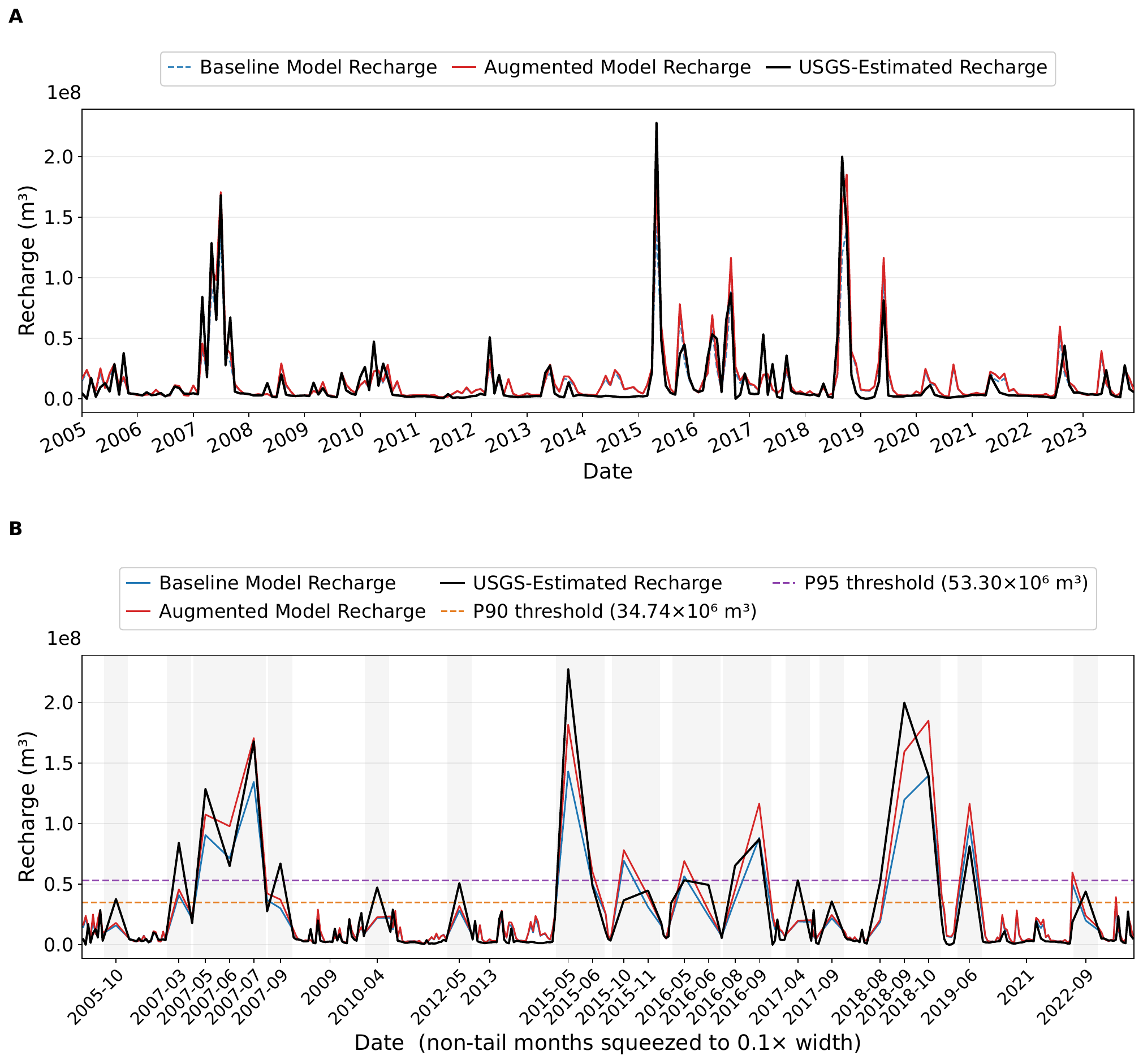}
    \caption{Comparison of recharge estimates for the Nueces basin over the 2005–2023 test period: USGS-estimated recharge, baseline ERT predictions, and the final augmented ERT predictions from the 15-seed ensemble. (A) Full test-period recharge time series, (B) Upper tail recharge-focused time series view with P90 and P95 exceedance thresholds marked for reference.}
    \label{fig:placeholder}
\end{figure}


\begin{figure}
    \centering
    \includegraphics[width=1\linewidth]{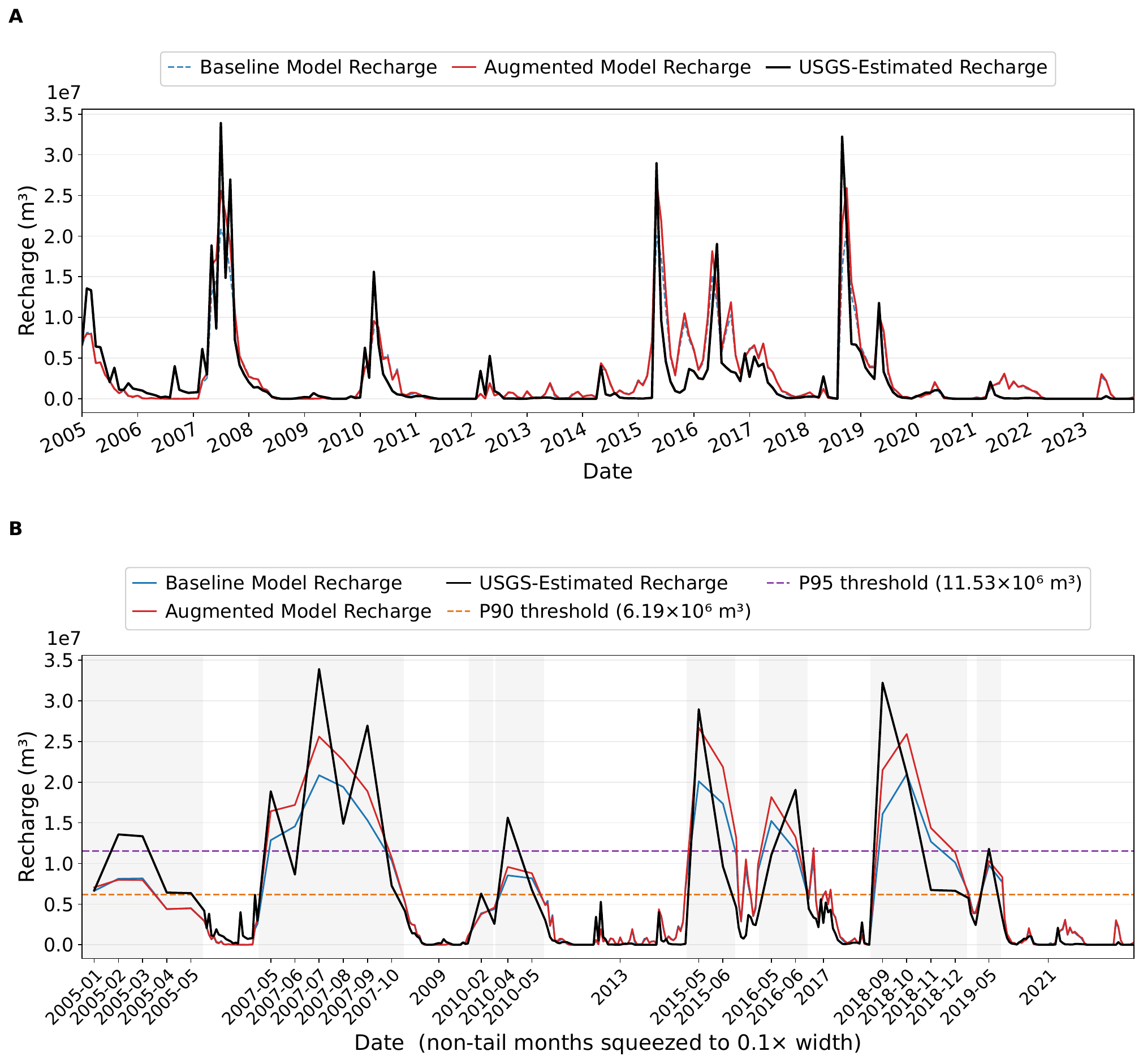}
    \caption{Comparison of recharge estimates for the Sabinal basin over the 2005–2023 test period: USGS-estimated recharge, baseline ERT predictions, and the final augmented ERT predictions from the 15-seeed ensemble. (A) Full test-period recharge time series, (B) Upper tail recharge-focused time series view with P90 and P95 exceedance thresholds marked for reference.}
    \label{fig:placeholder}
\end{figure}


\begin{figure}
    \centering
    \includegraphics[width=1\linewidth]{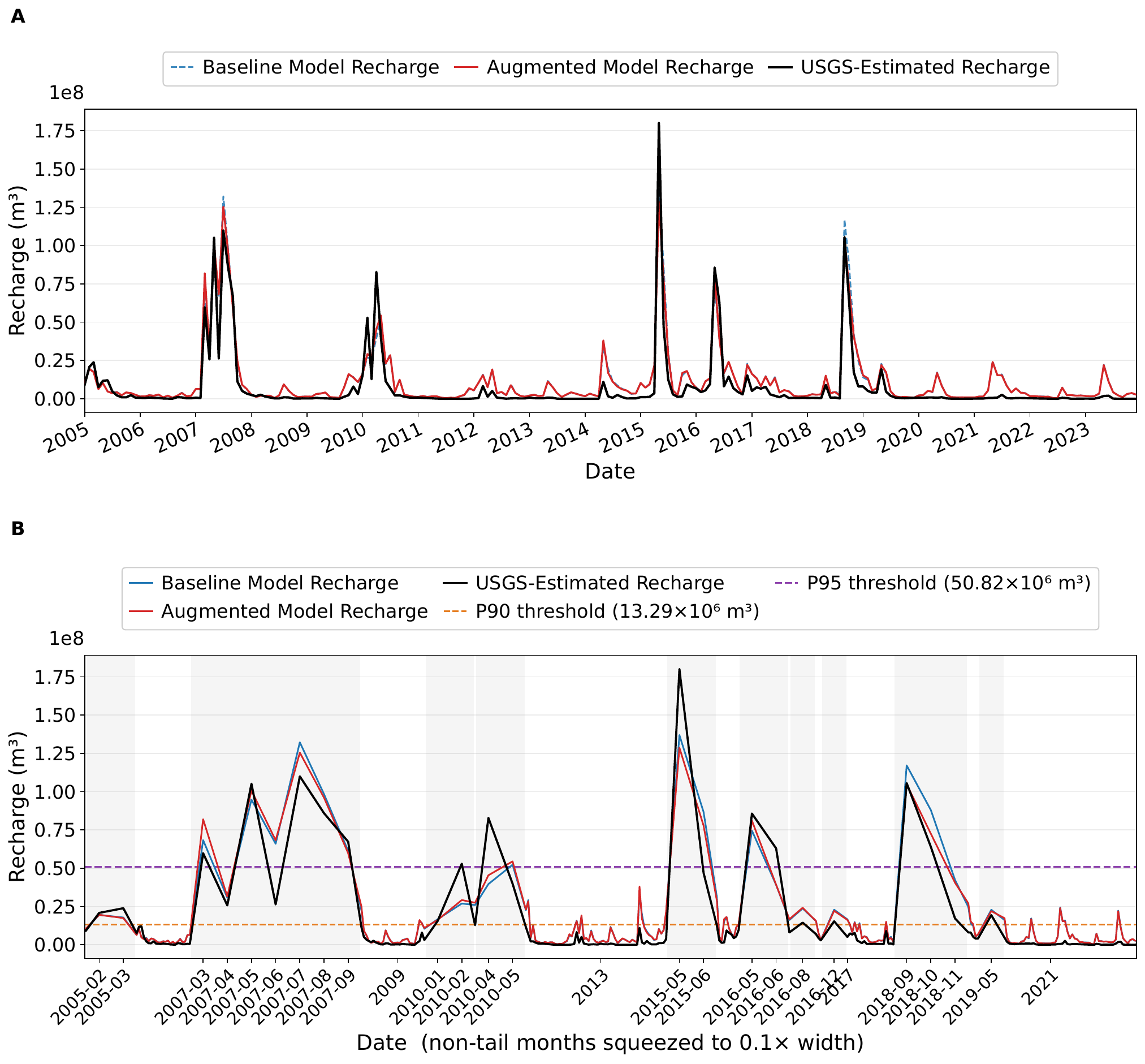}
    \caption{Comparison of recharge estimates for the Seco-Hondo basin over the 2005–2023 test period: USGS-estimated recharge, baseline ERT predictions, and the final augmented ERT predictions from the 15-seed ensemble. (A) Full test-period recharge time series, (B) Upper tail recharge-focused time series view with P90 and P95 exceedance thresholds marked for reference.}
    \label{fig:placeholder}
\end{figure}

Across all seven basins in Figs 6-12, the 15-seed ensemble resulted in improvement in mean $R^2_{\mathrm{tail},\mathrm{P90}}$ relative to the ERT baseline, demonstrating that the upper-tail augmentation benefits are reproducible rather than artifacts.The largest improvement in mean $R^2_{\mathrm{tail},\mathrm{P95}}$ occurred in Sabinal ($+0.57$, from $-0.31$ to $0.26$), followed by Frio ($+0.30$, from $0.09$ to $0.39$) and Blanco ($+0.24$, from $-0.32$ to $-0.08$).For overall R$^2$, although four basins (Cibolo, Nueces, Sabinal, Seco-Hondo) improved or matched relative to the baseline, three basins (Bexar, Blanco, Frio) showed modest reductions, reflecting the trade-off between overall R$^2$ and improved representation of upper-tail recharge events. Seco-Hondo exhibited the lowest variability in both R$^2$ and P90 ($\sigma = 0.00$ and $0.01$),while Seco-Hondo and Nueces showed comparably low variability on P95 ($\sigma \sim 0.03$),indicating their strong high precipitation-recharge coupling. Blanco exhibited the highest $R^2_{\mathrm{tail},\mathrm{P95}}$ variability ($\sigma = 0.13$), attributing to its narrow extent and absence of a significant flood plain. Stage~2a re-optimization (Table~6) further reduced $R^2_{\mathrm{tail},\mathrm{P95}}$ variability for Frio, with $\sigma$ decreasing from $0.14$ to $0.06$, and increased Bexar's mean $R^2$ from $0.28$ to $0.33$, although this remained below the baseline $R^2$ of 0.41.

\noindent\subsection{Critical Finding 3: Neural Network Architecture Comparison} 
\label{NeuralNetworkcomp}

Five denoising network architectures were compared in Stage~3 using each basin's optimized configuration. Architecture performance was evaluated on the individual metrics ($R^2$, $R^2_{\mathrm{tail},\mathrm{P90}}$, $R^2_{\mathrm{tail},\mathrm{P95}}$) rather than the composite metric, $\varphi$ (Equation~\eqref{eq:composite}), which served only as an internal optimization objective for the agentic AI search. On these individual metrics, no alternative architecture produced a consistent, meaningful improvement over the default CMLP with 3 layers (CMLP3) across all three metrics. Table~\ref{tab:architecture} lists the best non-default alternative for each basin and the differences (alternative--CMLP3) for each evaluation metric.
\begin{table}[!htbp]
\centering
\caption{Stage~3 architecture comparison: differences (best non-default alternative $-$ $\varepsilon_{\mathrm{CMLP3}}$, where $\varepsilon$ is the residual) on individual evaluation metrics ($R^2$, $R^2_{\mathrm{tail},\mathrm{P90}}$, $R^2_{\mathrm{tail},\mathrm{P95}}$), based on a single seed per basin. Positive values indicate the alternative architecture outperforming CMLP3 on that metric, while negative values indicate underperformance.}


\label{tab:architecture}
\begin{tabular}{lcccc}
\toprule
Basin & Best Alternative & $\Delta R^2$ & $\Delta R^2_{\mathrm{tail},\mathrm{P90}}$ & $\Delta R^2_{\mathrm{tail},\mathrm{P95}}$ \\
\midrule
Bexar      & $\varepsilon_{\mathrm{CMLP3}}$ & $+0.03$ & $-0.01$ & $-0.01$ \\
Blanco     & $\varepsilon_{\mathrm{CMLP3}}$ & $+0.07$ & $-0.02$ & $-0.09$ \\
Cibolo     & Transformer                    & $-0.03$ & $+0.00$ & $+0.03$ \\
Frio       & $\varepsilon_{\mathrm{CMLP3}}$ & $-0.01$ & $-0.02$ & $+0.02$ \\
Nueces     & $\varepsilon_{\mathrm{CMLP3}}$ & $-0.01$ & $-0.03$ & $-0.05$ \\
Sabinal    & $\varepsilon_{\mathrm{CMLP3}}$ & $-0.01$ & $-0.03$ & $+0.02$ \\
Seco-Hondo & $\varepsilon_{\mathrm{CMLP3}}$ & $+0.00$ & $+0.01$ & $+0.01$ \\
\bottomrule
\end{tabular}
\end{table}

Across all basins, differences between the best non-default alternative and CMLP3 fell within $\pm 0.05$ for every metric, with the one exception of Blanco's $R^2$ ($+0.07$). Even there, the $R^2$ gain was paired with a $-0.09$ drop in $R^2_{\mathrm{tail},\mathrm{P95}}$, so no alternative architecture delivered consistent improvement across all three metrics, $R^2$, $R^2_{\mathrm{tail},\mathrm{P90}}$, and $R^2_{\mathrm{tail},\mathrm{P95}}$. We therefore adopted CMLP3 as the final architecture for all seven basins, on grounds of cross-basin consistency, interpretability, and computational cost. The larger architectures (LSTM, CNN\_1D, Transformer) did not provide systematic advantage at the tabular feature scale of this pipeline, indicating that augmentation strategy, rather than denoiser complexity, is the primary driver of pipeline performance.

\noindent \subsection{Feature Importance and SHAP Analysis} 

The relative importance of hydroclimatic features across all subbasins within a given basin, in terms of their contribution to basin-average recharge predictions, was quantified using global SHAP analysis coupled with the final ERT model trained on the augmented data across all 15 seeds. We first calculated aggregated percent contribution of each feature separately across all subbasins to basin-scale recharge predictions, then ranked these aggregated contributions.  The top three most influential features and their aggregated contributions for each basin are presented in Table~\ref{tab:shap_rank}. 

In five basins (Nueces, Seco-Hondo, Frio, Cibolo, Blanco) precipitation-related features, including current month P, and the 3-month and 6-month rolling-averaged P (P\textsubscript{RA\_3} or P\textsubscript{RA\_6}), emerged as the most critical features for predicting basin-average recharge, confirming that precipitation remains the primary driver of aquifer recharge. In the remaining two basins (Sabinal and Bexar), however, drought indices at the 6- to 12-month accumulation windows (SPEI-6 and SPEI-12) emerged as the most critical features for basin-average predictions, with SPEI-12 alone accounting for 38.0\% predicted recharge variability in the Sabinal basin and three SPEI variants collectively accounting for 60.2\% of recharge variability in the Bexar basin. The greater importance of drought indices in these two basins is likely due to the ephemeral nature of the rivers, which limits focused recharge along the river channels, and to high frequency of no-recharge events, which occurred at least 10\% of the monthly records in both basins.

\begin{table}[!htbp]
\centering
\caption{Top three most influential hydroclimatic features in each basin. Results were obtained using global SHAP analysis coupled with the final ERT model trained on the augmented data. Rankings are based on aggregated contribution of each feature across subbasins in a given basin to the basin-average recharge prediction.}
\label{tab:shap_rank}
\begin{tabular}{lccc}
\toprule
Basin & Rank-1 Feature & Rank-2 Feature & Rank-3 Feature \\
\midrule
Nueces     & P (49.3\%)                     & P\textsubscript{RA3} (22.7\%) & $\Delta T$ (8.8\%) \\
Seco-Hondo & P\textsubscript{RA3} (29.6\%) & P (27.3\%)                     & SPEI-6 (21.2\%) \\
Frio       & P (28.8\%)                     & P\textsubscript{RA3} (23.0\%) & SPEI-12 (12.5\%) \\
Sabinal    & SPEI-12 (38.0\%)               & SPEI-9 (20.1\%)                & P\textsubscript{RA3} (14.3\%) \\
Bexar      & SPEI-12 (23.8\%)               & SPEI-6 (19.8\%)                & SPEI-9 (16.7\%) \\
Cibolo     & P\textsubscript{RA3} (31.3\%) & SPEI-6 (21.0\%)                & P (15.2\%) \\
Blanco     & P (23.1\%)                     & P\textsubscript{RA6} (20.0\%) & SPEI-6 (17.8\%) \\
\bottomrule
\end{tabular}
\end{table}

\begin{figure}[h!]
    \centering
    \includegraphics[width=1\linewidth]{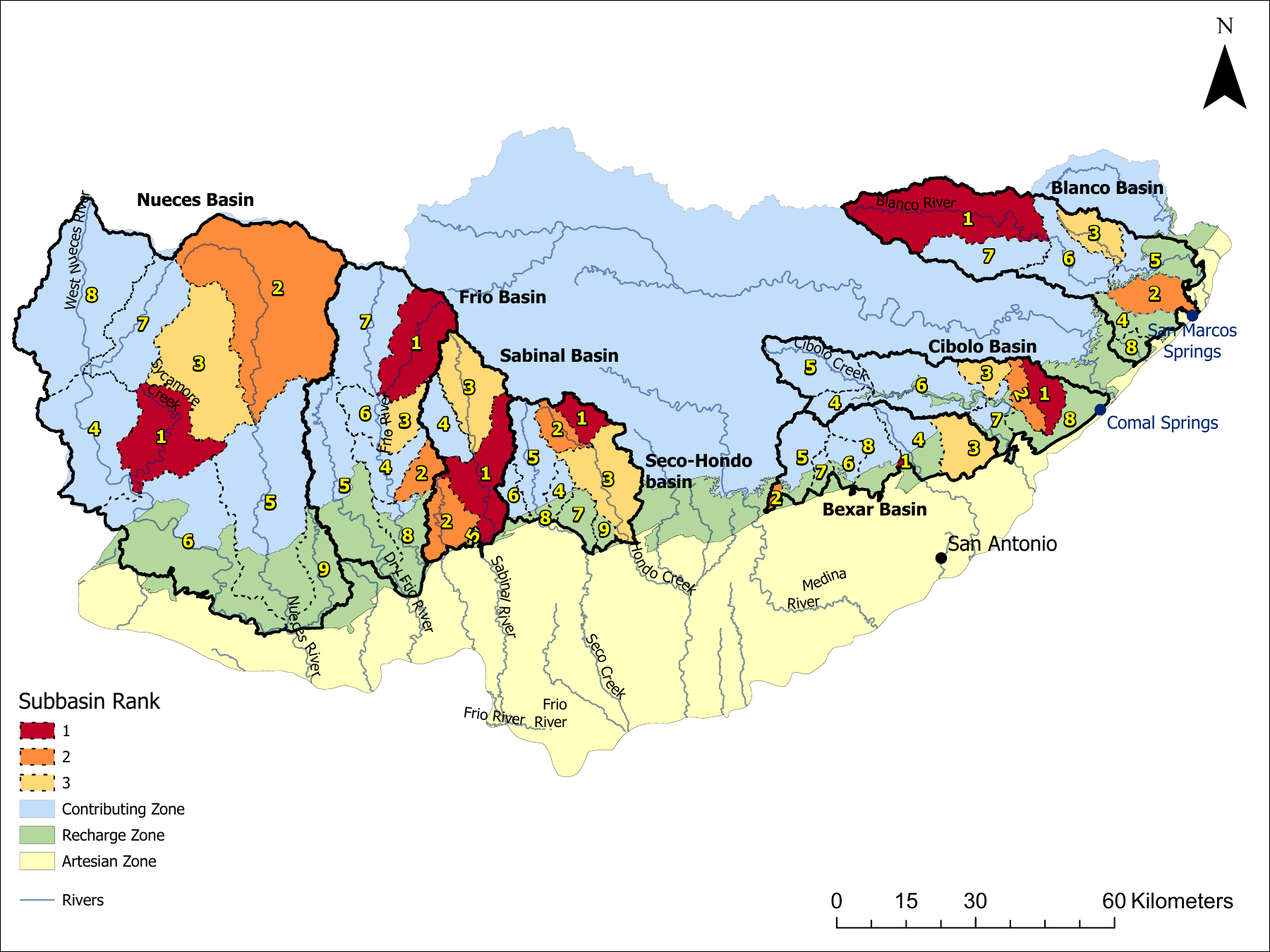}
    \caption{ERT-SHAP-derived importance of each subbasin's contribution to basin-average recharge.}
    \label{fig:subbasinRank}
\end{figure}

Next, we computed aggregated SHAP-based contributions of all features for each subbasin within a given basin to basin-average recharge. Unlike the global SHAP analysis discussed above, which aggregated the contribution of each distinct feature across all subbasins, the current analysis aggregated the contributions of all features for each subbasin, allowing the relative contribution of each subbasin to basin-average recharge to be ranked. In this construction, the importance of each subbasin was assessed based on the combined effect of all hydroclimatic features. Results for all basins are shown in Figure~\ref{fig:subbasinRank}, where darker colors represent the subbasins with higher contributions to basin-average recharge. The numeric rankings underlying these maps are provided in Table S1.

\section{Discussion}
\label{Sec:Conclusion}

\noindent \subsection{Effectiveness of Diffusion-Based Synthetic Augmentation} 

Accurate prediction of sporadic, extreme recharge events is critical for karst aquifer systems in semi-arid regions, such as the Edwards Aquifer system. The aquifer can accept large amounts of runoff through karst features in streambeds over the Recharge Zone, and these events are important for replenishing aquifer storage following extended droughts. Improving the representation of these extreme events is therefore a key goal of recharge modeling.

A conditional DDPM-based framework is well-suited for augmenting the training dataset with synthetic samples of sporadic, extreme recharge events, thereby mitigating bias toward non-extreme events. ERT, like other tree-based AI models, can only predict values observed during training. Augmenting the training dataset with physically plausible synthetic samples in the extreme tails gives the model access to recharge values and the associated feature combinations it would not otherwise encounter. Because the diffusion model is conditional, synthetic samples conform to the learned hydroclimate features-recharge relationships. The physical cap was on extreme values rarely invoked. The diffusion model learned the underlying recharge distribution and almost never generated extreme recharge values above the maximum recharge value in the training data, indicating that the hard-coded bound functions remain as a safeguard rather than a binding-constraint.

A conditional DDPM-based framework led to notable improvements in predicting extreme recharge events. Mean upper-tail metric performance ($R^2_{\mathrm{tail},\mathrm{P90}}$ and $R^2_{\mathrm{tail},\mathrm{P95}}$) improved in all seven basins from baseline to final configuration. Phase 2 final $R^2_{\mathrm{tail},\mathrm{P90}}$ gains ranged from +0.02 (for Seco-Hondo) to +0.13 (for Nueces), and $R^2_{\mathrm{tail},\mathrm{P95}}$ gains from +0.02 (for Seco-Hondo) to +0.57 (for Sabinal). Phase 1 results, obtained using the phase~1 settings, before the Phase~2 search, already achieved tail improvements in five of seven basins, with the largest Phase 1 gains reaching +0.10 for $R^2_{\mathrm{tail},\mathrm{P90}}$ and $+0.59$ for $R^2_{\mathrm{tail},\mathrm{P95}}$ for Sabinal, and $+0.09$ for $R^2_{\mathrm{tail},\mathrm{P90}}$ and $+0.41$ for $R^2_{\mathrm{tail},\mathrm{P95}}$ for Frio. The improvement observed under Phase~1 settings configuration in most basins suggests that the conditional DDPM framework is well-suited to tabular hydrologic data augmentation without extensive hyperparameter tuning.
The $R^2$ versus tail-$R^2$ trade-off seen in some basins follows from the targeted design of the augmentation.  Three basins (Nueces, Sabinal, Cibolo) improved on $R^2$, $R^2_{\mathrm{tail},\mathrm{P90}}$, and $R^2_{\mathrm{tail},\mathrm{P95}}$ simultaneously in the Phase 2 final configuration, and Seco-Hondo improved on both tail metrics with $R^2$ remained flat; the trade-off is basin-dependent, not intrinsic to the conditional DDPM-based framework.

\noindent \subsection{Merits of the Agentic AI Experimentation Protocol} 

The multi-stage Phase 2 protocol shows how agentic AI, in which autonomous agents design, execute, and evaluate sequences of numerical experiments, can add measurable value to a hydroclimatic prediction pipeline. It improved on the Phase 1 settings in three ways.

First, it recovered basins from augmentation failure. Upper-tail recharge projection for the Cibolo basin in Phase 1 collapsed, with $R^2_{\mathrm{tail},\mathrm{P95}}$ dropping from 0.18 to $-2.57$. The collapse was resolved in Phase 2, by discovering that only a minimal number of synthetic samples (55 synthetic samples across two high-recharge bands) were needed. This non-trivial finding that ‘less synthetic data augmentation could perform better’ is unlikely to emerge from manual tuning. The Phase 2 final means for the Cibolo basin (mean $R^2$=0.54, mean $R^2_{\mathrm{tail},\mathrm{P90}}$=0.52, and mean $R^2_{\mathrm{tail},\mathrm{P95}}$=0.24) exceeded baseline ERT model performance on all three metrics, showing that the agentic protocol can diagnose and correct failure modes through systematic parameter exploration.

Second, Phase 2 amplified gains in basins with strong climate-recharge coupling. Nueces reached mean $R^2_{\mathrm{tail},\mathrm{P90}}$ = 0.71 and $R^2_{\mathrm{tail},\mathrm{P95}}$ = 0.66, up from baselines 0.58 and 0.45. Seco-Hondo recovered from its modest Phase 1 decline to match the $R^2$ baseline, while exceeding the baseline on both tail metrics (mean $R^2_{\mathrm{tail},\mathrm{P90}}$ = 0.74, mean $R^2_{\mathrm{tail},\mathrm{P90}}$ = 0.52, mean $R^2$ = 0.82). Bexar's mean $R^2_{\mathrm{tail},\mathrm{P90}}$ and $R^2_{\mathrm{tail},\mathrm{P95}}$ reached 0.63 and 0.50, up from baselines 0.51 and 0.33, indicating that the zero-inflated preprocessing strategy significantly benefited from targeted optimization.

Third, the 15-seed reproducibility testing (Stage~2/2a) addresses a common gap in the AI hydrology literature, where results are typically reported for a single random seed. Comparing the 15-seed mean against baseline gives a more robust assessment of whether augmentation genuinely helps. Frio basin results are instructive: its Phase 1 single-seed $R^2_{\mathrm{tail},\mathrm{P95}}$ (0.49) looked strong, but the Phase 2 final mean across 15 seeds (0.39 ± 0.06) reflects the more stable, representative performance level, still well above baseline (0.09), but with quantified uncertainty, making it more reliable figure for operational deployment.

\noindent \subsection{Basin-Specific Behavior and Hydrogeological Controls} 

The SHAP analysis of the final augmented models (Section 4.5, Table 8) identified two distinct categories based on the most influential hydroclimatic features in predicting basin-average recharge. In basins with less-frequent zero recharge (<5\% of the time), precipitation-related features $(current P, PRA_3, PRA_6)$ emerged as the most critical feature explaining basin-average recharge, as precipitation is the main contributor to aquifer recharge. In basins with frequent zero-recharge (>10\% of the time), the dominant influence shifts to drought indices (SPEI-6 and SPEI-12), which integrate the climatic water balance over the preceding 6 and 12 months. This suggests that antecedent moisture conditions influence recharge in these basins, where recharge is frequently interrupted.  Each individual basin exhibits distinct augmentation responses, discussed next.

\noindent \textbf{Basins with less-frequent zero-recharge (Frio, Nueces, Cibolo, Blanco, Seco-Hondo).} Because these basins experience less frequent zero-recharge, they are well-suited for standard PowerTransformer preprocessing and $R^2$ scoring during cross-validation. The basins demonstrated a wide spectrum of augmentation responses. The Nueces and Seco-Hondo basins achieved the strongest performance (mean $R^2 = 0.82$ for both, mean $R^2_{\mathrm{tail},\mathrm{P90}} = 0.71$ and $0.74$, mean $R^2_{\mathrm{tail},\mathrm{P95}} = 0.66$ and $0.52$, respectively) and are the basins in which precipitation-related features accounts for the largest SHAP contribution (P $= 49.3\%$ for Nueces, P\textsubscript{RA3} $= 29.6\%$ for Seco-Hondo; Table~8). The Frio basin showed substantial overall tail improvement (mean $R^2_{\mathrm{tail},\mathrm{P95}}$ increased from $0.09$ to $0.39$ and $\Delta\mathrm{P95}$ increased by $0.30$) with the final configuration using 79 synthetic rows concentrated in the upper tail (K = 26 for the P98+ band). For the Cibolo basin, Phase~1 defaults degraded performance on all metrics ($\Delta R^2 = -0.98$, $\Delta\mathrm{P90} = -1.86$, $\Delta\mathrm{P95} = -2.75$); Phase~2 identified a need for a much smaller augmentation configuration (55 rows, two bands), which recovered performance above baseline on every metric ($R^2$ increased from $0.41$ to $0.54$, P90 from $0.42$ to $0.52$, P95 from $0.18$ to $0.24$). The Blanco basin was the most difficult. Mean $R^2_{\mathrm{tail},\mathrm{P95}}$ remained negative, though it improved from $-0.32$ to $-0.08$,and the progressive improvement across phases shows that the pipeline still delivers incremental benefit for this basin.

\noindent \textbf{Basins with frequent zero-recharge (zero-inflated basins) (Bexar, Sabinal).} These basins require fundamentally different preprocessing due to their bimodal distribution of zeros and extreme recharge values. The Bexar basin exhibits approximately 42.5\% zero-recharge months in the test period, while the Sabinal basin shows 21.9\% zeros. Both required log1p transformation before PowerTransformer (double transform) to stabilize the diffusion model’s noise process. Using MAE, instead of $R^2$, as the tuning metric for cross-validation was essential for the Bexar basin to prevent the optimizer from trivially predicting zeros. Drought-index features were more influential features of modeling basin-average recharge in both basins, per the final SHAP decomposition (SPEI-12 = 38.0\% for Sabinal; SPEI-12 + SPEI-6 + SPEI-9 = 60.2\% combined for Bexar; Table 8). The Sabinal basin displayed the most dramatic tail improvement of any basin (mean $R^2_{\mathrm{tail},\mathrm{P90}}$ increased from $0.39$ to $0.49$, $\Delta\mathrm{P90}_{\mathrm{total}} = +0.10$; mean $R^2_{\mathrm{tail},\mathrm{P95}}$ increased from $-0.31$ to $0.26$, $\Delta\mathrm{P95}_{\mathrm{total}} = +0.57$), with nearly all of the P95 gain achieved in Phase~1 ($+0.51$ relative to the Phase 2 baseline) and a modest additional $+0.06$ from Phase~2. The Sabinal baseline differs between Table~\ref{tab:performance} ($R^2_{\mathrm{tail},\mathrm{P95}}$ = $-0.38$) and Table~\ref{tab:final} ($-0.31$) because the baseline ERT was refitted with the Phase 2 feature configuration (SPEI windows [6, 9, 12] and $R^2$ cross-validation scoring).The Bexar basin's improvement was distributed more evenly across the two phases (Phase~1 $\Delta\mathrm{P95} = +0.02$, Phase~2 additional $\Delta\mathrm{P95} = +0.15$), with substantial Phase~2 tail gains (mean $R^2_{\mathrm{tail},\mathrm{P90}}$ increased from $0.51$ to $0.63$, mean $R^2_{\mathrm{tail},\mathrm{P95}}$ increased from $0.33$ to $0.50$).

\noindent \subsection{Subbasin Prioritization} 

The subbasin SHAP rankings (Figure~\ref{fig:subbasinRank}, Table S1) translate the model’s feature importance into location-specific guidance for identifying which subbasins carry the most predictive weight, and hence contribute most, for basin-average recharge. These weights reflect the compounding effects of subbasin-scale hydroclimate features (P, T, SPEI, seasonality) that favor basin-scale recharge, as summarized in Table 2.  
Across the EAR, precipitation in the Contributing Zone generates runoff that drains into streams, which carry this water volume to the Recharge Zone, where it contributes to recharge through streambed infiltration. Thus, higher precipitation, lower temperature, milder drought conditions across subbasins in the Contributing Zone would conceptually be associated with higher recharge in the basin, as these conditions are favorable for generating surface runoff that drains into streams.  Precipitation in the Recharge Zone and infiltration from the streambed directly recharge the aquifer.  

Figure~\ref{fig:subbasinRank} displays the SHAP-based importance ranking of subbasins in each basin, with the top three contributing subbasins highlighted in color. The Nueces and Frio basins in the western EAR are generally the largest contributors to aquifer recharge (Table~\ref{tab:recharge_stats}). In both basins, the SHAP analysis indicates that the agentic AI identified subbasins within the Contributing Zone as the most important, reflecting the importance of precipitation supplying the rivers’ headwaters to basin-average recharge. Table~\ref{tab:recharge_stats} indicates that current-month and 3-month average rolling precipitation together explain 72.0\% and 51.8\% of basin-scale recharge in the Nueces and Frio basins, respectively. Additionally, the subbasins contributing least to the recharge models are located nearly entirely on the Recharge Zone, again emphasizing the importance of runoff and subsequent streamflow to recharge in these two basins. Both the Nueces and Frio basins have subbasins on the Contributing Zone in the far northwest that contribute relatively less compared to other Contributing Zone subbasins. It may be that streamflow from runoff in these regions does not effectively reach the Recharge Zone.

Precipitation is also an important recharge controlling feature at the basin scale for the Seco-Hondo, Cibolo, and Blanco basins. As in the Nueces and Frio basins, the most important subbasins are associated with streamflow from the Contributing Zone. Exceptions seem to occur in the Blanco and Cibolo basins where the second ranked subbasins are located on the Recharge Zone. On closer inspection, however, these subbasins contain significant local streams known to contribute substantially to recharge: Dry Comal Creek in the Cibolo basin and Sink Creek in the Blanco basin. As in the western basins, the least important subbasins lie within the Recharge Zone and contain no significant streams. The most important subbasin in the Blanco basin is on the Contributing Zone and includes the headwaters of the Blanco River. This corresponds well with the location of heavy precipitation events associated with historical severe flooding \cite{FURL201890}, and the agentic AI model successfully captured that phenomenon.

In the Bexar and Sabinal basins, the most important basin-scale features are the SPEI indices. This suggests that, in these basins, antecedent moisture conditions in the soil and epikarst are more important than runoff and the resulting streamflow. Consistent with this interpretation, the most important subbasins in the Bexar basin lie within the Recharge Zone, where interstream (i.e., diffuse) recharge can be substantial and antecedent moisture is critical for infiltration and recharge (Sun et al., 2020). The most important subbasin in the Sabinal basin also lies within the Recharge Zone, but it contains the channel of the basin's major stream. This suggests that both focused and diffuse recharge may contribute in the Sabinal basin, with neither clearly dominant.

Subbasin area does not appear to affect a subbasin's importance for recharge. The top-ranked subbasin in the Bexar basin is the smallest, while large subbasins in the Nueces, Frio, Blanco, and Cibolo basins rank near the bottom. The subbasin analysis indicates that subbasins generating significant streamflow are critical for recharge, whereas recharge in subbasins without significant streams is governed mainly by antecedent moisture. Although these general concepts are well known, the specific locations within each basin that matter most had not been explicitly identified before this analysis. Such information is critical for identifying candidate areas for conservation, which can be difficult to justify and accomplish in the Contributing Zone. The results of this study suggest that upper watershed areas are especially important in several basins and warrant further analysis. Additional monitoring, data collection, and, where possible, confirmation with physics-based models could strengthen the basis for acquiring conservation easements in these areas. 

\noindent \subsection{Comparison with Existing Approaches} 

Traditional approaches to data scarcity in groundwater modeling include SMOTE and GAN-based augmentation. The diffusion-based approach differs in three ways: (1) the conditional formulation preserves feature–target relationships, whereas SMOTE interpolates independently in feature space; (2) the band-targeted strategy controls exactly which quantile ranges are augmented, whereas most GAN formulations generate from the full training distribution; and (3) the reverse diffusion process combined with physical caps guards against physically unrealistic values. 

\noindent \subsection{Limitations} 

This study has three limitations. First, the pipeline was developed and validated on a single aquifer system (the Edwards Aquifer); generalization to other aquifer types (e.g., alluvial, fractured rock) requires further work. Second, computational constraints limited the agentic search to diffusion-model hyperparameters (architecture, learning rate, band composition, quantile collapse, synthetic sample volume, etc.). The search did not extend to the ERT model hyperparameters, to the feature-engineering step, or to other upstream components. With more compute, these extensions are natural, and further optimization could reduce seed-to-seed variance and yield incremental performance gains, for example through multi-objective optimization that explicitly balances overall $R^2$ against tail performance, or through longer stability searches in basins where the current 15-seed standard deviation is still non-trivial. Third, the monthly temporal resolution may not capture sub-monthly recharge dynamics; extension to sub-monthly data, where available, is a direction for future work.

\noindent \subsection{Future Directions} 

Future work should explore: (1) extending the agentic search to ERT hyperparameters, feature engineering, and other pipeline components held fixed in this current study; (2) investigating how SHAP attribution shifts per basin between normal-recharge and extreme-recharge conditions — for example, whether the basins with precipitation as the most influential feature lean more heavily on SPEI-related features during dry conditions, and whether the basins with SPEI as the most influential feature lean more heavily on precipitation during wet extremes; (3) transfer learning across aquifer systems to reduce the basin-specific optimization burden; (4) application to other aquifer types (alluvial, fractured rock) to test generalizability; and (5) hybrid optimization protocols combining agentic AI search with physics-based numerical modeling, where physical processes across most-critical subbasins to basin-scale recharge can be simulated to further qualify or eliminate the most critical subbasins from further consideration for conservation easements.

\vspace{10cm}
\section{Conclusions}
\label{Sec:Conclusion}

This study introduced an ERT-Diffusion pipeline coupling ensemble machine learning (Extremely Randomized Trees) with generative AI (conditional Denoising Diffusion Probabilistic Models) to generate rare synthetic high aquifer recharge samples, enhancing representation of sporadic high recharge events in the training dataset, and hence, preventing bias toward the more frequent low- and medium-recharge events during validation and testing. The applicability of the model was tested on seven basins of the karstic Edwards Aquifer system in south-central Texas in the United State. The key findings are organized hierarchically as three major findings and one minor finding.

\noindent \textbf{Major finding 1}: Conditional diffusion augmentation is effective even before systematic optimization. Using the Phase 1 settings, before the Phase 2 search, synthetic augmentation improved $R^2_{\mathrm{tail},\mathrm{P95}}$ in five of seven basins, and $R^2_{\mathrm{tail},\mathrm{P90}}$ in the same five basins. Sabinal showed the largest improvement ($R^2_{\mathrm{tail},\mathrm{P95}}$ improved from $-0.38$ to +0.20, and $\Delta\mathrm{P95}$ = +0.59), moving from worse-than-mean prediction to genuine skill at extreme quantiles. Frio's $R^2_{\mathrm{tail},\mathrm{P95}}$ rose by +0.41, from 0.09 to 0.49. These Phase 1 results show that conditional diffusion-based augmentation is effective for enriching data-scarce extreme distributions in tabular hydrological data, independent of hyperparameter optimization.

\noindent \textbf{Major finding 2}: Agentic AI optimization adds value. The multi-stage Phase 2 protocol, consisting of a 50-experiment hyperparameter search, 15-seed reproducibility testing, and architecture comparison, produced tail-metric improvements over the baseline in all seven basins and delivered three outcomes. First, it recovered Cibolo from its Phase 1 collapse ($R^2_{\mathrm{tail},\mathrm{P95}}$ from $-2.57$ to 0.24) by finding a minimal augmentation configuration (55 rows, two bands) that the Phase 1 settings had missed. Second, it amplified gains in strongly coupled basins: Nueces rose to mean $R^2_{\mathrm{tail},\mathrm{P95}}$ = 0.66 (the highest in the study), and Seco--Hondo reached mean $R^2$ = 0.82 with mean $R^2_{\mathrm{tail},\mathrm{P95}}$ = 0.52. Third, the 15-seed reproducibility analysis confirmed mean metric improvement over baseline in all seven basins and also showed that single-seed $R^2_{\mathrm{tail},\mathrm{P95}}$ can vary substantially (e.g., Frio Stage 2 $\sigma$ = 0.14 before Stage 2a stability optimization), which is why multi-seed validation is necessary in stochastic generative modeling. Seco-Hondo had the lowest variance ($\sigma_{R^2} = 0.00$, $\sigma_{\mathrm{P90}} = 0.01$, $\sigma_{\mathrm{P95}} = 0.03$). Across all seven basins, mean $R^2_{\mathrm{tail},\mathrm{P95}}$ improved from baseline to final configuration, with gains ranging from +0.02 (Seco-Hondo) to +0.57 (Sabinal).

\noindent \textbf{Major Finding 3}: Coupling agentic-AI modeling with SHAP analysis reveals actionable feature importance and subbasin rankings.  SHAP decomposition of the final augmented models produced two results with practical significance. First, feature importance across subbasins identifies two-distinct patterns: basin-scale recharge in five basins (Nueces, Seco-Hondo, Frio, Cibolo, Blanco) is strongly influenced by precipitation terms (current precipitation and their 3- to 6-month rolling averages), whereas recharge in other two basins (Sabinal, Bexar) are largely affected by drought and antecedent moisture conditions, represented by SPEI at 6- to 12 accumulation windows. Second, the model revealed that the subbasins in the Contributing Zone are the most critical for basin influenced mostly by precipitation terms, while subbasins in the Recharge Zone are the most critical in basins influenced by drought. The ability to identify subbasins critical to recharge in complex hydrological settings can help locate candidate sites for enhanced monitoring and conservation easements, supporting long-term sustainability of the aquifer for consumptive use and ecological functions.

\noindent \textbf{Minor Finding 4}: The pipeline's performance is robust to the choice of diagnosing architecture. The five-architecture comparison confirmed CMLP3 (CMLP with 3 layers) as the default denoising network for all seven basins. When evaluated on individual metrics ($R^2$, $R^2_{\mathrm{tail},\mathrm{P90}}$, $R^2_{\mathrm{tail},\mathrm{P95}}$) rather than the composite optimization metric, no alternative was consistently better. Larger architectures (LSTM, CNN-1D, Transformer) provided no systematic advantage at the tabular feature scale of this pipeline, which again points to augmentation strategy, not denoiser complexity, as the driver of pipeline performance.

The AI modeling framework distinguished two basin types by recharge pattern: regular basins, with sporadic high recharge and relatively infrequent zero recharge, and zero-inflated basins, with sporadic high recharge and frequent zero recharge (>10\% of the time). Each type requires its own preprocessing and scoring strategies. Within the regular basins, responses to synthetic sample augmentation varied considerably. The Cibolo basin required a minimal augmentation configuration (55 synthetic samples across two upper-tail recharge bands) after Phase 1 defaults caused its collapse, whereas the Nueces basin responded strongly to aggressive enrichment of the upper tail bands. The pipeline therefore accommodates diverse recharge patterns through basin-type-specific preprocessing and basin-specific parameter tuning, rather than through structural changes to the method itself.

In summary, these findings support conditional diffusion models as a practical tool for augmenting tabular hydrological data in hydrologic systems where upper-tail events are scarce in the training set. The full pipeline, including the agentic-AI-driven experimentation protocol and the SHAP-based feature and subbasin diagnostics, provides a reproducible framework for environmental and hydrological AI applications in which accurate upper-tail prediction and spatially varying interpretability both matter for resource management and sustainability decisions.

\section*{CRediT authorship contribution statement}
\noindent \textbf{Pramod Lekhak:} Conceptualization, Data curation, Formal analysis, Methodology, Writing – original draft, Visualization, Writing review \& editing.
\textbf{Debaditya Chakraborty:} Conceptualization, Methodology, Formal analysis, Writing – original draft, Writing – review \& editing, Supervision. 
\textbf{Hakan Ba\c sa\u gao\u glu:} Conceptualization, Methodology, Writing – original draft, Writing – review \& editing.
\textbf{F. Paul Bertetti:}   Conceptualization, Writing review \& editing, Funding acquisition.

\section*{Declaration of competing interest}
The authors declare that they have no known competing financial interests or personal relationships that could have appeared to influence the work reported in this paper.

\section*{Data availability}
\noindent  The code, datasets and results supporting this study are pubically available at https://github.com/pramodlekhak/GenAI-Ensemble-Agentic-Framework

\section*{Acknowledgements}
This material is based on work supported by the EAA (award number SAT0004071). Any opinions, findings, conclusions, or recommendations expressed in this publication are those of the authors and do not necessarily reflect the views of the EAA.

\section*{Declaration of generative AI use}
During the preparation of this work, the authors used Claude to improve the visual presentation of Figures~3, 4, S1, and~S2 and the readability of the manuscript. After using this tool, the authors reviewed and edited the content as needed and take full responsibility for the content of the published article.



\newpage
\bibliographystyle{plainnat}
\bibliography{References.bib}

\end{document}